\pdfoutput=1
\documentclass[11pt,letterpaper]{article}
\usepackage[letterpaper,margin=1in]{geometry}
\usepackage{times}
\usepackage{xspace}
\usepackage[dvipsnames]{xcolor}
\usepackage{graphicx}
\usepackage{amsmath}
\usepackage{amssymb}
\usepackage{booktabs}
\usepackage[numbers,sort&compress]{natbib}
\usepackage[format=plain,labelformat=simple,labelsep=period,font=small,compatibility=false,singlelinecheck=false]{caption}
\usepackage[font=footnotesize,skip=3pt,subrefformat=parens]{subcaption}
\usepackage{microtype}
\usepackage{color,colortbl}
\usepackage{enumitem}
\usepackage{tabularx}
\usepackage{xstring}
\usepackage{multirow}
\usepackage{url}
\usepackage[hang,flushmargin]{footmisc}
\usepackage{etoolbox}
\usepackage{placeins}
\usepackage{float}
\usepackage{adjustbox}
\usepackage{tikz}

\definecolor{linkblue}{rgb}{0.21,0.49,0.74}
\usepackage[breaklinks,colorlinks,allcolors=linkblue]{hyperref}
\usepackage[capitalize]{cleveref}
\crefname{section}{Sec.}{Secs.}
\crefname{table}{Table}{Tables}
\crefname{figure}{Fig.}{Figs.}

\newcommand{\ours}{KENT\xspace}

\renewcommand{\paragraph}[1]{\smallskip\noindent\textbf{#1}\enspace}

\newcommand{\Gset}{\mathcal{G}}
\newcommand{\Gacc}{\Gset_{\mathrm{acc}}}
\newcommand{\Gface}{\Gset_{\mathrm{av}}}
\newcommand{\Pset}{\mathcal{P}}
\newcommand{\Bset}{\mathcal{B}}
\newcommand{\Mset}{\mathcal{M}}
\newcommand{\Tset}{\Theta}
\newcommand{\render}{\mathcal{R}}
\newcommand{\Eimg}{E_{\mathrm{I}}}
\newcommand{\Etxt}{E_{\mathrm{T}}}
\newcommand{\vggf}{\phi}
\newcommand{\dstyle}{\Delta_{\mathrm{sty}}}
\newcommand{\normal}[1]{\widehat{#1}}

\newcommand{\Lfr}{\mathcal{L}_{\mathrm{id}}}
\newcommand{\Ldir}{\mathcal{L}_{\mathrm{dir}}}
\newcommand{\Lpatch}{\mathcal{L}_{\mathrm{patch}}}
\newcommand{\Lcon}{\mathcal{L}_{\mathrm{con}}}
\newcommand{\Ltv}{\mathcal{L}_{\mathrm{tv}}}

\renewenvironment{abstract}{\begin{center}{\bfseries\large Abstract}\end{center}\vspace{-0.6em}\noindent\small}{\par\vspace{0.5em}}
\def\paperTitle{KENT: Accessory-Based Identity Masking for Privacy-Preserving 3D Facial Avatars}

\title{\vspace{-2.2em}\paperTitle}
\author{%
\begin{tabular}{@{}*{2}{>{\centering\arraybackslash}p{0.49\textwidth}}@{}}
    Dawid Wolkiewicz & Anastasiya Pechko \\
    Wroclaw University of Science and Technology & Jagiellonian University \\
    Wroclaw, Poland & Krakow, Poland \\
    {\tt\small dawid.wolkiewicz@pwr.edu.pl} & {\tt\small anastasiya.pechko@doctoral.uj.edu.pl} \\[1.5em]
    Przemys{\l}aw Spurek & Piotr Syga \\
    Jagiellonian University & Wroclaw University of Science and Technology \\
    Krakow, Poland & Wroclaw, Poland \\
    {\tt\small przemyslaw.spurek@uj.edu.pl} & {\tt\small piotr.syga@pwr.edu.pl}
\end{tabular}}
\date{}

\begin{document}
\maketitle

\begin{center}
  \includegraphics[width=\textwidth]{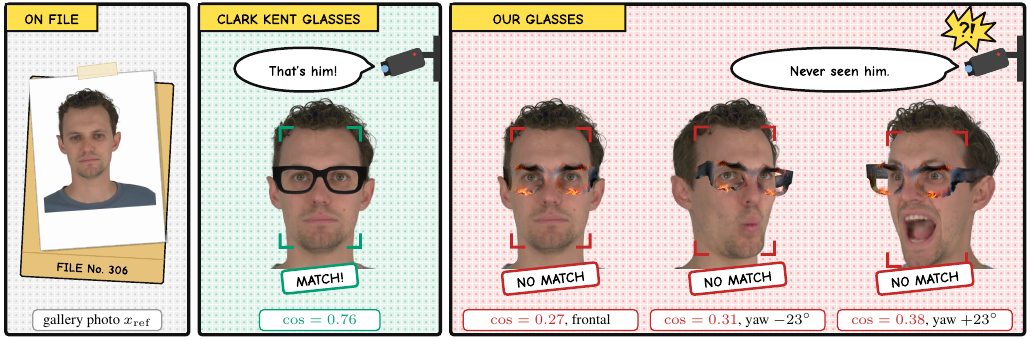}
  \captionsetup{type=figure}\caption{\ours{} protects a head avatar from recognition by optimizing only its accessory, leaving face parameters unchanged. Plain glasses preserve recognition, while prompt-guided optimization (e.g., ``fire'') makes the avatar unrecognizable. Scores show FaceNet cosine similarity (threshold $\tau = 0.498$). Neither FaceNet nor the photograph is used during optimization.}
  \label{fig:teaser}
\end{center}

\begin{abstract}
Every frame a~photorealistic head avatar renders shows its subject's face, and the avatars we evaluate verify as their subjects at a~$100\%$ true-accept rate. Most facial-privacy methods would protect such an avatar by modifying its face, at the cost of the resemblance it is built to provide. We present \ours{}, which protects a~3D Gaussian head avatar from face recognition by optimizing only the accessory it wears, leaving the face unmodified. \ours{} optimizes all parameters of the accessory's Gaussians to lower the rendered avatar's similarity to a~photograph of the subject under an ensemble of recognizers and sampled camera poses. To make the accessory appear deliberately chosen, we stylize it from a~user's text prompt, adapting CLIP-guided Gaussian stylization. On 62 NeRSemble avatars and against held-out recognizers, \ours{} reaches a~mean protection rate of $0.62$, the highest among the compared accessory-based methods. The optimized accessory changes $8.4\%$ of the visible face pixels, yet matches the protection of CLIP2Protect ($0.61$), which changes $75.4\%$. In a~user study with 72 participants, \ours{} is rated the most natural of the protection methods and is ranked first in $57.3\%$ of image and $65.3\%$ of video rankings.
\end{abstract}

\section{Introduction}
\label{sec:intro}

Photorealistic head avatars support arbitrary viewpoints and poses and are already used in telepresence~\cite{applepersona}. Their near-photographic fidelity~\cite{saito2024relightable} preserves facial features encoded by face-recognition systems, making every rendered frame a~potential recognition probe. In our evaluation, all avatars achieve a~$100\%$ true-accept rate (TAR) against photographs of their subjects at a~false-accept rate (FAR) of $10^{-3}$ across all recognizers. When processed to uniquely identify a~natural person, such frames constitute special-category biometric data under Art.~9 of the GDPR~\cite{gdpr}. This raises the question of how individuals can use their own likeness in avatars without remaining identifiable by automated face recognition.

Existing identity-masking methods modify facial appearance through cloaking~\cite{shan2020fawkes, cherepanova2021lowkey}, adversarial makeup~\cite{shamshad2023clip2protect, sun2024diffam} or avatar perturbation~\cite{wolkiewicz2025aegis}. These approaches trade recognition protection against facial fidelity. Moreover, cloaking and makeup target static images, whereas avatars are continuously re-rendered across frames and poses.

Inspired by Clark Kent's disguise and evidence that glasses influence perceived identity~\cite{kramer2016disguising}, we preserve the unmodified face and place the adversarial signal on a~worn accessory (Fig.~\ref{fig:teaser}). Unlike previous adversarial accessories, introduced as eyeglass frames~\cite{sharif2016accessorize}, which exist as image patches or physical objects in front of a~camera, \ours{} integrates the accessory into the avatar's rigged 3D model, where it follows head motion during optimization as during avatar driving. A~single optimization produces a~perturbation that remains effective across expressions and viewpoints. We assume an adversary with access only to rendered frames (Sec.~\ref{sec:method:setting}) and address untargeted \emph{dodging}, where the avatar must evade recognition as its own subject.

Before optimization, avatars wearing the accessory achieve a~$99.2\%$ TAR. We optimize the accessory to reduce similarity to a~photograph of the subject across an ensemble of surrogate recognizers and a~distribution of camera viewpoints~\cite{athalye2018eot}. To avoid the artificial appearance of adversarial noise, we stylize the accessory with a~text prompt~\cite{howil2025clipgaussian, radford2021clip}.

In summary, our contributions are as follows:
\begin{itemize}
  \item \textbf{Accessory-only avatar protection.} \ours{} protects 3D~Gaussian avatars by optimizing a~rigged accessory while leaving the face unchanged. Covering $8.4\%$ of visible face area, it achieves a~protection rate (PR) of $0.62$ against held-out recognizers, outperforming other evaluated accessory-based methods.
  \item \textbf{Full-parameter accessory optimization.} Unlike prior work on 3D Gaussian scenes, which perturbs only diffuse color, \ours{} optimizes all accessory Gaussian parameters. Geometric changes improve PR over color-only optimization, while viewpoint sampling provides most of the robustness across poses.
  \item \textbf{Text-guided adversarial stylization.} \ours{} makes artifacts conspicuous rather than concealing them and enables text-defined styles. It adapts CLIP-guided Gaussian stylization to adversarial protection without measurable protection loss across evaluated prompts.
\end{itemize}

\indent Code is available at \url{https://github.com/Woleek/KENT}.

\section{Related Work}
\label{sec:related}

Protection against automated face recognition spans the recognition pipeline~\cite{wenger2023sok}; \ours{} addresses run-time evasion. We categorize prior work by the perturbed element (face or worn object) and application medium (2D image, physical object or 3D model).
Most methods modify the face itself. Cloaking adds imperceptible perturbations to published photographs to poison models trained on them~\cite{shan2020fawkes} or evade deployed recognizers~\cite{cherepanova2021lowkey, yang2021tipim, zhong2023opom}. Adversarial makeup shifts identity embeddings with synthesized cosmetic textures~\cite{shamshad2023clip2protect, sun2024diffam, yin2021advmakeup}, while generative approaches perturb faces with diffusion models~\cite{liu2024advdiffusion, salar2025weakdiffpure} or replace them with synthesized identities~\cite{li2023riddle, barattin2023attribute, hukkelas2019deepprivacy, hukkelas2023deepprivacy2, maximov2020ciagan}. All modify identity-bearing facial content.

Another family places perturbations on worn objects captured alongside the face: eyeglass frames~\cite{sharif2016accessorize, sharif2019agns}, hat-brim stickers~\cite{komkov2021advhat}, facial patches~\cite{xiao2021genap}, surgical masks~\cite{zolfi2022advmask}, differentiably rendered masks on reconstructed 3D faces~\cite{xie2025natmask}, and adversarial 3D meshes and patches~\cite{yang2023at3d, yang2025face3dadv}. These methods target camera capture or 2D image compositing. However, transfer to recognizers unseen during optimization remains an open challenge for physical attacks~\cite{wang2024physsurvey}.

Recent methods also operate on 3D face models. Closest to ours, AEGIS~\cite{wolkiewicz2025aegis} perturbs the diffuse color of a~GaussianAvatars~\cite{qian2024gaussianavatars} reconstruction to prevent verification and introduces the viewpoint-robust leakage metric we adopt. Protego optimizes a~pose-invariant privacy texture in FLAME UV space~\cite{wang2026protego}, while privacy-preserving self-avatars replace identity with a~synthesized one~\cite{wilson2025selfavatars}. Both modify the face. Beyond face recognition, 3D FaceShell adds Gaussians over the face to prevent attribute inference~\cite{bondurant2026faceshell}, while 3D-Gaussian adversarial camouflage targets object detectors and depth estimators~\cite{lou2025pga, lou2026rpga, zhang2025bitaa}.

When imperceptibility is impractical, some methods instead seek natural-looking perturbations~\cite{hu2021naturalistic, sun2023advinpainting, xie2025natmask, gong2023stealthystyle}. Text-guided adversarial makeup~\cite{shamshad2023clip2protect} uses prompts to select a~style that resembles makeup, with concealment as the objective. CLIP-guided Gaussian Splatting stylization~\cite{howil2025clipgaussian} has been studied outside adversarial protection, but deliberately making an adversarial worn object conspicuous through stylization remains largely unexplored. Among the methods compared in Table~\ref{tab:supp:related}, only \ours{} preserves the face unmodified while embedding the perturbation in a~3D avatar accessory, ensuring its presence in every rendered frame.

\begin{table}[t]
  \centering
  \small
  \providecommand{\cmark}{\ensuremath{\checkmark}}
  \providecommand{\xmark}{\ensuremath{\times}}
  \caption{Positioning of representative facial-privacy methods, grouped by the families of Sec.~\ref{sec:related}. \emph{Representation}: the medium that carries the perturbation; \emph{Pose-renderable}: the protection can be rendered at any pose; \emph{Face unmod.}: leaves the face's own geometry and appearance unchanged; \emph{Carried by asset}: the protection is part of the avatar asset, so every rendered frame carries it without additional processing; \emph{User-chosen style}: the user selects the visible style of the perturbation.}
  \label{tab:supp:related}
  \adjustbox{max width=\textwidth}{
  \begin{tabular}{llcccc}
    \toprule
    Method                                                                                           & Representation & Pose-renderable & Face unmod. & Carried by asset & User-chosen style \\
    \midrule
    \multicolumn{6}{l}{\emph{Image-space}} \\
    Fawkes, LowKey, WeakDiffPure~\cite{shan2020fawkes, cherepanova2021lowkey, salar2025weakdiffpure} & 2D image       & \xmark          & \xmark      & \xmark           & \xmark \\
    CLIP2Protect, DiffAM~\cite{shamshad2023clip2protect, sun2024diffam}                              & 2D image       & \xmark          & \xmark      & \xmark           & \cmark \\
    \midrule
    \multicolumn{6}{l}{\emph{Face-surface}} \\
    Protego~\cite{wang2026protego}                                                                   & UV texture     & \cmark          & \xmark      & \xmark           & \xmark \\
    AEGIS~\cite{wolkiewicz2025aegis}                                                                 & 3D Gaussians   & \cmark          & \xmark      & \cmark           & \xmark \\
    \midrule
    \multicolumn{6}{l}{\emph{Accessory-based}} \\
    Adv-Glasses~\cite{sharif2016accessorize, tong2021facesec}                                        & 2D image       & \xmark          & \cmark      & \xmark           & \xmark \\
    NatMask~\cite{xie2025natmask}                                                                    & UV texture     & \cmark          & \cmark      & \xmark           & \xmark \\
    \ours{}                                                                                          & 3D Gaussians   & \cmark          & \cmark      & \cmark           & \cmark \\
    \bottomrule
  \end{tabular}}
\end{table}

\section{Method}
\label{sec:method}

\begin{figure}[!t]
  \centering
  \includegraphics[width=\textwidth]{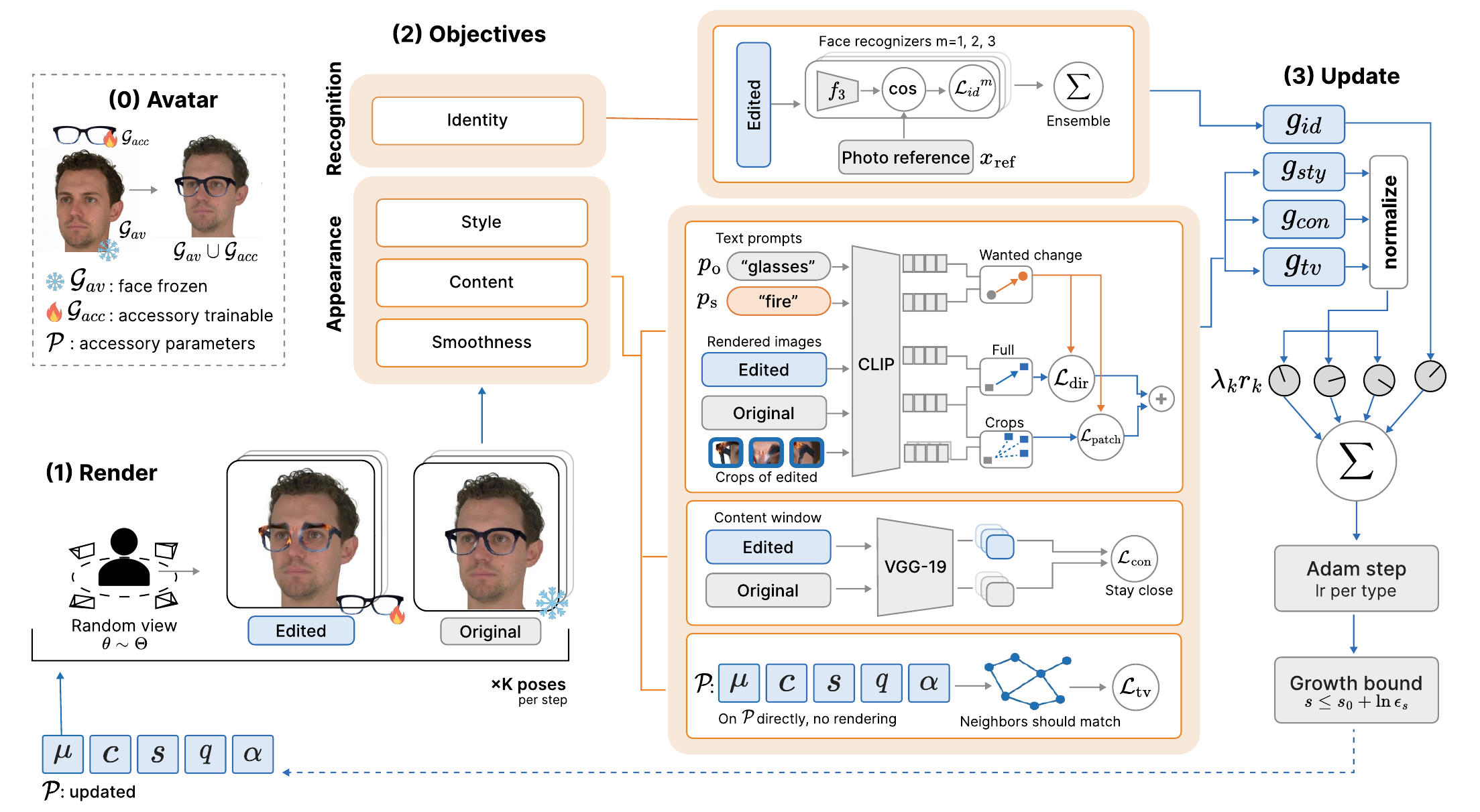}
  \caption{Overview of \ours{}. (0)~Only the accessory Gaussians $\Gacc$, with parameters $\Pset$, are optimized; the face Gaussians $\Gface$ are frozen. (1)~Each step renders the avatar at $K$ poses $\theta$ from the pose prior $\Tset$, with the current $\Pset$ (edited) and with its initial values (original, the anchor). (2)~$\Lfr^m$ compares the edited render with the photograph $x_{\mathrm{ref}}$ under each of three surrogate recognizers, $\Ldir$ and $\Lpatch$ align the render's change from the anchor with the style prompt, $\Lcon$ keeps the render close to the anchor, and $\Ltv$ smooths $\Pset$. (3)~The identity gradient $g_{\mathrm{id}}$ and the normalized $g_{\mathrm{sty}}$, $g_{\mathrm{con}}$ and $g_{\mathrm{tv}}$ are weighted and rescaled (Eq.~\eqref{eq:combine}) for an Adam step, followed by the growth bound.}
  \label{fig:pipeline}
\end{figure}

\ours takes a~reconstructed 3D Gaussian head avatar and a~worn accessory, and returns the same avatar with the accessory optimized so that renders of the avatar fail face verification, while the accessory still appears as a~deliberately stylized object. Fig.~\ref{fig:pipeline} gives an overview.

\subsection{Problem setting}
\label{sec:method:setting}

An avatar is a~set of 3D Gaussians $\Gset = \Gface \cup \Gacc$ rigged to a~FLAME mesh~\cite{li2017flame} following GaussianAvatars~\cite{qian2024gaussianavatars}, and rendered by the differentiable rasterizer $\render(\cdot\,;\theta)$ of~\cite{kerbl2023gaussians} at camera pose $\theta$. Each Gaussian carries a~center $\mu$, a~rotation quaternion $q$, an anisotropic log-scale $s$, an opacity logit $\alpha$, and degree-three spherical-harmonic (SH) color coefficients $c$. The zeroth-order coefficients encode diffuse color, while the remaining $45$ encode view-dependent appearance. Every Gaussian is bound to one mesh triangle and stores its parameters in that triangle's local frame, so the accessory moves with the head under animation: with $(\mathbf{R}_f, \mathbf{t}_f, \sigma_f)$ the rotation, translation and scale of the bound triangle~\cite{qian2024gaussianavatars}, the world-space parameters are $\mu^{\mathrm{world}} = \mathbf{R}_f(\sigma_f \mu) + \mathbf{t}_f$, $q^{\mathrm{world}} = q_f \otimes q/\lVert q \rVert$ and $s^{\mathrm{world}} = s + \log \sigma_f$, with $q_f$ the rotation $\mathbf{R}_f$ as a~quaternion. For simplicity, we bind the accessory to the head as a~single object; accessory-specific deformation or binding is outside the scope of this work.

\paragraph{Threat model.}
An adversary with access to the raw Gaussian asset could remove the accessory. We assume that the asset remains with the user or a~trusted renderer, and that the adversary receives only rendered frames. From an observed frame, a~recognition system detects and aligns the face, embeds it, and compares the embedding with that of a~photograph of the user under a~calibrated threshold. The user knows neither the embedding model nor that photograph. We therefore optimize against surrogate recognizers with one photograph of the subject, $x_{\mathrm{ref}}$, as the reference, and evaluate with a~held-out recognizer and a~photograph not used during optimization. The surrogates embed the face crop that detection and alignment produce from each render, and the loss uses no verification threshold. We do not pursue impersonation, which would require a~third party's identity as a~target and could facilitate identity fraud.

Three properties of the setting shape the method. First, in our main experiments the accessory covers only $5$--$11\%$ of the aligned face crop, too little for occlusion alone to protect the subject. Second, the accessory occupies a~fixed facial region, and a~recognizer whose discriminative features lie outside that region may respond only weakly to the perturbation the accessory carries. Third, the avatar is viewed from many poses, so the perturbation must hold across viewpoints.

\subsection{Accessory-constrained parameterization}
\label{sec:method:param}

We optimize the full parameter set of the accessory Gaussians, $\Pset = \{(\mu_i, c_i, s_i, q_i, \alpha_i)\}_{i \in \Gacc}$,
and freeze $\Gface$ entirely, so the protected asset contains the subject's original face bit-for-bit. Before optimization, we place the accessory on the face and
bind all its Gaussians to the same triangle.  Placement and binding  then stay fixed, and no Gaussians are added, split or pruned. Unlike prior adversarial work on 3D Gaussian scenes, which perturbs only diffuse
color~\cite{wolkiewicz2025aegis, lou2025pga}, we also optimize geometry, since
on an object this small color alone is not sufficient. Optimizing geometry,
however, can inflate Gaussians and fragment the accessory (Sec.~\ref{sec:exp:ablation}), which the growth bound (Sec.~\ref{sec:method:reg}) and the content term
(Sec.~\ref{sec:method:style}) counter, respectively.

\subsection{Recognition dodging}
\label{sec:method:fr}

\paragraph{Per-surrogate objective.}
We optimize against an ensemble $\Mset$ of three surrogates (the recognizers of Sec.~\ref{sec:exp:setup} other than the one held out for evaluation) so that the perturbation is not specific to a~single recognizer. For surrogate $m \in \Mset$ with $\ell_2$-normalized embedding $f_m$, we minimize the expected cosine similarity between the embeddings of the rendered avatar and of $x_{\mathrm{ref}}$ under the pose prior $\Tset$, following the expectation-over-transformation framework~\cite{athalye2018eot}:
\begin{equation}
  \Lfr^{m}(\Pset) \;=\; \mathbb{E}_{\theta \sim \Tset}
  \Big[\,\big\langle f_m\!\left(\render(\Pset;\theta)\right),\, f_m(x_{\mathrm{ref}}) \big\rangle \Big].
  \label{eq:fr}
\end{equation}
The pose prior $\Tset$ is a~Gaussian distribution over yaw and pitch, centered on the frontal view, which we expect to dominate conversational use. We approximate the expectation with a~Monte-Carlo average over $K$ independently sampled poses, clipped to the range of poses in which the face remains detectable. All renders during optimization use the neutral FLAME expression and head pose.

\paragraph{Combining surrogates.}
The accessory parameters $\Pset$ decompose into blocks $b \in \Bset$ by degree of freedom (position, color, scale, rotation, opacity). For each surrogate, we normalize its identity gradient $g_m$, with block components $g_m^b$, jointly across all blocks using a~single scalar,
\begin{equation}
  \normal{g}_m \;=\; \frac{g_m}{\sqrt{\textstyle\sum_{b \in \Bset} \lVert g_m^{b} \rVert_2^2}},
  \qquad g_m = \nabla_{\Pset}\, \Lfr^{m}.
  \label{eq:jointnorm}
\end{equation}
This gives each surrogate equal influence, regardless of its raw gradient magnitude. The block components $g_m^b$ of each surrogate's identity gradient differ in norm by an order of magnitude across blocks, with position, rotation and color dominating while scale and opacity carry smaller gradients (Sec.~\ref{sec:method:opt}). Per-block normalization, which projects each block independently to unit norm before combining surrogates, erases this structure. Because the identity gradient is summed with the gradients of the other terms before the optimizer step, inflating a~block whose identity gradient is small, such as scale or opacity, lets it dominate the regularizers in that block; a~block gradient of constant unit norm also varies little from step to step, which Adam converts into steps of nearly maximal size. Eq.~\eqref{eq:jointnorm} equalizes each surrogate's overall influence while preserving the relative magnitudes between blocks.

The ensemble direction is a~weighted combination
\begin{equation}
  g_{\mathrm{id}} \;=\; \sum_{m \in \Mset} w_m\, \normal{g}_m ,
  \qquad
  w_m \propto \max\!\big(\mathrm{EMA}(\Lfr^{m}),\, \kappa\big),
  \label{eq:ensemble}
\end{equation}
with $\mathrm{EMA}$ an exponential moving average over steps (decay $0.8$) and the floor $\kappa = 0.01$. The weights sum to one, and surrogates that still match the reference dominate the direction. The ensemble identity loss is $\Lfr = \sum_m w_m \Lfr^{m}$.

\paragraph{Surrogate weights.}
A~surrogate whose smoothed similarity falls below $\kappa$ keeps the small raw weight $\kappa$ and is still pushed away from the reference, whereas a~weight proportional to the similarity itself would turn negative below zero and reverse that surrogate's contribution. The direction $g_{\mathrm{id}}$ is not the gradient of $\sum_m w_m \Lfr^{m}$: dividing each surrogate by its own norm is itself an adaptive reweighting, with effective weight $w_m / \lVert g_m \rVert$ on surrogate $m$, and we treat those effective weights as constant within a~step.

\subsection{Accessory stylization}
\label{sec:method:style}

To make the accessory appear intentional, we shape its appearance with a~text-conditioned, CLIP-guided style objective, adapting CLIPGaussian~\cite{howil2025clipgaussian} to adversarial protection.

\paragraph{Style direction.}
Given a~style prompt $p_{\mathrm{s}}$ and a~noun phrase $p_{\mathrm{o}}$ naming the accessory class, we form a~direction in CLIP~\cite{radford2021clip, cherti2023openclip} space by contrasting their template-averaged text embeddings,
\begin{equation}
  \dstyle \;=\; \normal{\Big(
    \overline{\Etxt(\mathcal{Q}(p_{\mathrm{s}}))} - \overline{\Etxt(\mathcal{Q}(p_{\mathrm{o}}))}
  \Big)},
  \label{eq:styledir}
\end{equation}
with $\Eimg$ the $\ell_2$-normalized CLIP image embedding, $\Etxt$ the CLIP text embedding, and the bar the $\ell_2$-normalized average over a~fixed set of prompt templates $\mathcal{Q}$. Subtracting the object embedding makes the objective reward changes toward the style and not toward resemblance to the object class itself.

\paragraph{Per-pose anchors.}
The style loss asks that the displacement of the current render's CLIP embedding from the embedding of a~reference image with the unchanged accessory point along $\dstyle$. CLIPGaussian uses a~photograph, but no photographs exist for views drawn from the continuous pose prior $\Tset$, so we render the avatar at each sampled pose $\theta$ with the accessory at its initial parameters $\Pset_0$ (the anchor render). Both renders are cropped by $W_\theta$ to the bounding box of the avatar's non-background region in the anchor render (the \emph{content window}). Let $I_\theta = W_\theta(\render(\Pset;\theta))$ and $I^0_\theta = W_\theta(\render(\Pset_0;\theta))$ be the windowed current and anchor renders. With $a_\theta = \Eimg(I^0_\theta)$ and $d_\theta = \Eimg(I_\theta) - a_\theta$, the directional term is
\begin{equation}
  \Ldir(\theta) \;=\; 1 - \bigg\langle
    \frac{d_\theta}{\sqrt{\lVert d_\theta \rVert_2^{2} + \epsilon^{2}}}, \dstyle
  \bigg\rangle ,
  \label{eq:dir}
\end{equation}
where $\epsilon$ keeps the normalization and its gradient finite at initialization, when the current render equals the anchor render and therefore $d_\theta = 0$. In the original CLIPGaussian setting the reference is a~photograph and $\lVert d_\theta \rVert$ is bounded below by reconstruction error. With a~render at the initial parameters as the reference, $d_\theta$ is exactly zero at initialization. Hard normalization ($d / \lVert d \rVert$) is singular at this point, and a~clamp $\max(\lVert d_\theta \rVert, \delta)$ on the denominator yields a~first-step gradient of magnitude $1/\delta$, which is very large for the small $\delta$ of standard normalization routines and grows without bound as the clamp is tightened. The $\epsilon$-regularized form of Eq.~\eqref{eq:dir} yields the bounded gradient $-\dstyle/\epsilon$ as $d_\theta \to 0$ and coincides with hard normalization for $\lVert d_\theta \rVert \gg \epsilon$. The content window excludes the large background area, which contributes no gradient and would otherwise dilute the directional signal and dominate the feature activations of the content term of Eq.~\eqref{eq:content}.

\paragraph{Local texture on a~small object.}
A~direction over the whole content window captures global tone but little texture. We therefore also adopt the patch term of~\cite{howil2025clipgaussian}, which draws $N_{\mathrm{crop}}$ random crops per view, perspective-warps each, and scores each crop directionally as in Eq.~\eqref{eq:dir} against the encoding of the full anchor render, $a_\theta^{\mathrm{full}} = \Eimg(\render(\Pset_0;\theta))$. Since the accessory occupies only about $1.3\%$ of the rendered frame, only $22\%$ of uniformly placed crops overlap it, and the remaining crops contribute no useful gradient yet still divide the mean, which weakens the texture gradient by a~factor of about $4$ in our measurements. We therefore restrict crop origins to windows that overlap the accessory's rendered footprint at each sampled pose. With $d_{\theta,j} = \Eimg(\mathrm{crop}_j(\render(\Pset;\theta))) - a_\theta^{\mathrm{full}}$ the displacement of the $j$-th crop's embedding, the patch term is
\begin{equation}
  \Lpatch(\theta) = 1 - \frac{1}{N_{\mathrm{crop}}} \sum_{j} \bigg\langle
    \frac{d_{\theta,j}}{\sqrt{\lVert d_{\theta,j} \rVert_2^{2} + \epsilon^{2}}}, \dstyle
  \bigg\rangle .
  \label{eq:patch}
\end{equation}
The composite style loss weights the two terms by $\omega_{\mathrm{dir}}$ and $\omega_{\mathrm{patch}}$: $\mathcal{L}_{\mathrm{sty}} = \omega_{\mathrm{dir}} \Ldir + \omega_{\mathrm{patch}} \Lpatch$. Since its gradient is normalized as a~whole (Sec.~\ref{sec:method:opt}), only the ratio $\omega_{\mathrm{dir}}/\omega_{\mathrm{patch}}$ affects the update, balancing global tone and local texture; values are reported in Sec.~\ref{sec:method:impl}.

The directional and patch terms use the same per-pose anchor render but encode it over different domains: the directional term compares the cropped avatar region against the anchor's encoding of that same region, while the patch term compares local crops against the anchor's full-frame encoding, so that a~crop's direction is measured relative to the whole unstylized view. The footprint that restricts crop origins is computed at each sampled pose from the initial-parameter render as the region in which the render changes when the accessory is suppressed.

\paragraph{Content preservation.}
The style term has no notion of the accessory's spatial structure, which we preserve with a~perceptual content loss~\cite{gatys2016style, howil2025clipgaussian} on VGG-19~\cite{simonyan2015vgg} features $\vggf_l$ of the windowed current and anchor renders,
\begin{equation}
  \Lcon(\theta) \;=\; \sum_{l} \frac{1}{N_l} \big\lVert \vggf_l(I_\theta) - \vggf_l(I^0_\theta) \big\rVert_2^2 ,
  \label{eq:content}
\end{equation}
where $N_l$ is the number of entries of $\vggf_l$.

\subsection{Regularization}
\label{sec:method:reg}

Without regularization, the identity gradient produces high-frequency per-Gaussian noise in the optimized attributes, most visible in color. We suppress it with a~smoothness term, the point-set analog of total variation~\cite{rudin1992tv}. Let $\mathcal{E}$ denote the edge set of a~nearest-neighbor graph on the accessory Gaussian centers, fixed at initialization. For an optimized attribute $\mathbf{z}_i \in \{\mu_i, c_i, s_i, q_i, \alpha_i\}$ of Gaussian $i$, we define
\begin{equation}
  \Ltv \;=\; \frac{1}{|\mathcal{E}|} \sum_{(i,j) \in \mathcal{E}}
  \big\lVert \mathbf{z}_i - \mathbf{z}_j \big\rVert_2 ,
  \label{eq:tv}
\end{equation}
where all SH coefficients are treated as one attribute. In Eq.~\eqref{eq:total}, $\Ltv$ sums this term over all optimized attributes. A~squared difference is a~Dirichlet energy whose gradient is proportional to the local difference, so it attenuates everything in proportion and blurs the accessory uniformly. The unsquared norm has a~subgradient of constant magnitude in the difference direction, so it pushes small per-edge differences toward zero while applying no stronger restoring force to large differences than to small ones; it therefore favors piecewise-constant attributes with sharp transitions~\cite{rudin1992tv}. On positions, the term acts as a~contraction between neighboring Gaussians. For the rotation attribute we align quaternion signs across each edge before differencing, since $q$ and $-q$ denote the same rotation and would otherwise register a~spurious maximal difference.

\paragraph{Bounding Gaussian growth.}
The smoothness term penalizes differences between neighboring Gaussians and not the size of any one of them, so a~group of neighbors that inflates together is penalized only along its boundary, by a~force that does not grow with the inflation. Without a~bound, a~few Gaussians inflate in this way into spikes (Sec.~\ref{sec:exp:ablation}). We bound the growth by projecting the log-scales after each optimization step onto $s_i \le s_{i,0} + \ln \epsilon_s$ for all $i \in \Gacc$, where $s_{i,0}$ is the initial log-scale and $\epsilon_s$ is the maximum growth factor along any axis.

\subsection{Optimization}
\label{sec:method:opt}

The objective collects four terms,
\begin{equation}
  \mathcal{L}(\Pset) \;=\;
  \lambda_{\mathrm{id}} \Lfr
  + \lambda_{\mathrm{sty}} \mathcal{L}_{\mathrm{sty}}
  + \lambda_{\mathrm{con}} \Lcon
  + \lambda_{\mathrm{tv}} \Ltv ,
  \label{eq:total}
\end{equation}
where $\Lfr$ is the ensemble identity loss of Sec.~\ref{sec:method:fr} and the style and content terms are averaged over the $K$ poses sampled per step. Since the raw gradient norms of the four terms differ by more than an order of magnitude, fixed weights on the raw gradients would let the largest term dominate. We log the raw gradients every $10$ steps of the default optimization on the $10$-subject subset with IR152 held out. Within the identity gradient of one surrogate, the median norm per parameter block is $4.2\times10^{-2}$ for position, $3.9\times10^{-2}$ for rotation, $3.2\times10^{-2}$ for color, $1.4\times10^{-2}$ for scale and $3.3\times10^{-3}$ for opacity, so the largest and the smallest block differ by a~factor of $12.8$, a~structure that normalizing each block separately would discard. Across the terms of Eq.~\eqref{eq:total}, the median raw gradient norm is $0.12$ for the content term, $0.071$ for the identity term and $0.0074$ for the smoothness term. For the style term it is $0.089$ for the directional and $0.036$ for the patch component before the internal weights $\omega_{\mathrm{dir}}, \omega_{\mathrm{patch}}$, and $3.3$ after them; since only the ratio of these weights affects the update (Sec.~\ref{sec:method:style}), their scale is a~convention. Without the internal weights the medians differ by a~factor of $16$, and the weighted style term raises this to $447$. Similar to GradNorm~\cite{chen2018gradnorm}, we divide each term's gradient by its norm over an initial calibration window, so that $\lambda_k$ sets each term's relative pull at calibration. The update direction is
\begin{equation}
  \tilde{g} \;=\;
  \lambda_{\mathrm{id}}\, r_{\mathrm{id}}\, g_{\mathrm{id}}
  + \!\!\sum_{k \in \{\mathrm{sty},\, \mathrm{con},\, \mathrm{tv}\}}\!\!
  \lambda_k\, r_k\, \normal{g}_k ,
  \label{eq:combine}
\end{equation}
where $\normal{g}_k$ is the gradient of term $k$ normalized as in Eq.~\eqref{eq:jointnorm}, $r_k$ is the ratio of the term's smoothed raw gradient norm to its mean over the calibration window, and the identity direction $g_{\mathrm{id}}$, which already combines unit-norm surrogate gradients, is not normalized again. Adam~\cite{kingma2015adam} applies $\tilde{g}$ in place of the gradient of Eq.~\eqref{eq:total}, with per-degree-of-freedom learning rates.

\paragraph{Gradient balancing.}
Each factor of Eq.~\eqref{eq:combine} is $r_k = \mathrm{EMA}(M_k)/\bar{M}_k$, where $M_k$ is the term's raw gradient norm and $\bar{M}_k$ the mean of $\mathrm{EMA}(M_k)$ over the calibration window, and $r_k = 1$ for every term until the window ends. The moving average filters the step-to-step variance of the $K$-view Monte-Carlo estimate. For the identity term, $M_{\mathrm{id}} = \sum_m w_m \lVert g_m \rVert$ is the loss-weighted mean of the per-surrogate norms before normalization. After the window, for the style, content and smoothness terms, $r_k\,\normal{g}_k$ equals $g_k/\bar{M}_k$ up to the smoothing of the norm; each term therefore follows its own raw gradient with a~weight fixed at calibration. In our runs the identity, style and content factors grow over optimization while the smoothness factor stays near one. The norm of $g_{\mathrm{id}}$ is at most one and decreases as the surrogate directions disagree; it ranges from $0.53$ to $0.84$ (median $0.66$) over the logged steps above.

\subsection{Implementation details}
\label{sec:method:impl}
The style encoder is the OpenCLIP~\cite{cherti2023openclip} ViT-B/32 trained on LAION-2B, and prompts are averaged over the 79 ImageNet templates of~\cite{radford2021clip}, following CLIPGaussian~\cite{howil2025clipgaussian}. The pose prior has a~standard deviation of $0.2$\,rad in yaw and pitch. The loss weights of Eq.~\eqref{eq:total} are $\lambda_{\mathrm{id}}=1$, $\lambda_{\mathrm{sty}}=0.5$, $\lambda_{\mathrm{con}}=0.4$ and $\lambda_{\mathrm{tv}}=0.5$, the internal style weights are $\omega_{\mathrm{dir}}=5$ and $\omega_{\mathrm{patch}}=90$, and the growth bound of Sec.~\ref{sec:method:reg} uses $\epsilon_s=3$. The bound is one-sided because we did not observe excessive shrinkage. The content loss uses the conv4\_2 and conv5\_2 layers of VGG-19. The patch term uses $N_{\mathrm{crop}}=32$ crops of $128$\,px per view, and $\epsilon=0.1$ in Eqs.~\eqref{eq:dir} and~\eqref{eq:patch}. The smoothness graph uses $8$ nearest neighbors. The gradient balance of Eq.~\eqref{eq:combine} is calibrated over steps $5$--$19$ with an EMA factor of $0.9$, and the surrogate weights of Eq.~\eqref{eq:ensemble} use an EMA factor of $0.8$, initialized at the first value. The learning rates are $10^{-4}$ (position), $10^{-2}$ (base color), $5\cdot10^{-3}$ (higher-order SH), $5\cdot10^{-3}$ (scale), $10^{-3}$ (rotation) and $5\cdot10^{-2}$ (opacity).

\section{Experiments}
\label{sec:experiments}

All experiments use four-fold leave-one-recognizer-out evaluation: each method is optimized against three of the four recognizers (Sec.~\ref{sec:exp:setup}) and tested on the held-out one, with per-recognizer thresholds calibrated on LFW~\cite{huang2008lfw} at FAR $10^{-3}$. Renders are $960\times540$ on a~white background. Unless stated otherwise, \ours{} uses $K=5$ prior-sampled poses per step (Eq.~\eqref{eq:fr}), $300$ Adam steps, ``Fire'' style and ``glasses'' object prompts. Optimizing one avatar for one fold takes $290$\,s (median over $208$ runs, 10th--90th percentile $282$--$299$\,s) on a~single NVIDIA RTX 4090 Laptop GPU (16\,GB). Encoders, loss weights and other constants are detailed in Sec.~\ref{sec:method:impl}.

\subsection{Experimental setup}
\label{sec:exp:setup}

\paragraph{Data and accessories.}
We use 62 NeRSemble subjects~\cite{kirschstein2023nersemble}, reconstructed with GaussianAvatars~\cite{qian2024gaussianavatars} using VHAP FLAME tracking~\cite{qian2024vhap}. One same-capture frontal image per subject is the optimization-only reference $x_{\mathrm{ref}}$ (Eq.~\eqref{eq:fr}). A~second same-camera photograph, taken at another instant, serves as verification. The identification and viewpoint prototype averages embeddings of the remaining photographs, excluding those from the reference instant. Main results use a~manually-placed TRELLIS-generated glasses pair~\cite{xiang2025trellis}.

\paragraph{Recognizers.}
The four public-weight recognizers used in prior facial-privacy work~\cite{yin2021advmakeup, hu2022amtgan, shamshad2023clip2protect, sun2024diffam} are IR152~\cite{deng2019arcface}, IRSE50~\cite{hu2018senet}, MobileFace~\cite{chen2018mobilefacenets} and FaceNet~\cite{schroff2015facenet}. SCRFD~\cite{guo2022scrfd} detects and aligns renders. Single-recognizer baselines use the same three-model ensemble~\cite{shamshad2023clip2protect, sun2024diffam}.

\paragraph{Protection metrics.}
(i)~\emph{Verification.} Protection rate (PR) is the fraction of subjects whose protected frontal render's cosine similarity to the verification photo falls below the held-out threshold. Margin is mean subject-wise similarity minus threshold, negative when protected and informative at PR saturation. Pairwise margin differences are threshold-independent. (ii)~\emph{Identification.} We rank protected renders by cosine similarity in a~gallery of all subject prototypes and $\sim$10k CelebA distractor identities~\cite{liu2015celeba}. Re@$n$ is the fraction of probes with true identity among the $n$ nearest entries. (iii)~\emph{Viewpoint robustness.} Following AEGIS~\cite{wolkiewicz2025aegis}, we render each avatar over a~$9\times9$ yaw-pitch grid within $\pm0.5$\,rad (pose-prior range) and score each view's similarity to the subject prototype with the held-out recognizer. The fraction of views verified as the subject across thresholds forms the leakage curve. Operating-point leak rate (op-leak) is its value at the calibrated threshold. Viewpoint-robust leakage (VRL-AUC) is the area from that threshold to $1$, normalized by interval length. Both require pose-renderable 3D or UV-space objects. Image-space methods and Adv-Glasses operate on one 2D image and receive single-view metrics only.

\paragraph{Quality metrics.}
Protected frontal crops are compared with a~shared reference, the accessory-free unmodified avatar. Modified area (mod-area) is the percentage of visible face pixels whose maximum per-channel change exceeds $0.01$ for colors in $[0,1]$. It measures the footprint of a~change, and SSIM~\cite{wang2004ssim}, PSNR and LPIPS~\cite{zhang2018lpips} its magnitude. KID~\cite{binkowski2018kid} against subjects' real photographs measures distributional naturalness and, unlike FID, is unbiased at our sample size.

\paragraph{Compared methods and controls.}
Controls are the unmodified avatar, pre-optimization plain accessory and per-Gaussian random-color accessory. Comparisons (Sec.~\ref{sec:related}) include face-modifying methods, frontal-render image-space Fawkes~\cite{shan2020fawkes}, LowKey~\cite{cherepanova2021lowkey}, CLIP2Protect~\cite{shamshad2023clip2protect} and WeakDiffPure~\cite{salar2025weakdiffpure} and pose-renderable 3D face-surface Protego~\cite{wang2026protego} and AEGIS~\cite{wolkiewicz2025aegis}, and face-preserving accessories, Sharif et al.'s eyeglass frames~\cite{sharif2016accessorize} in the digital-only FaceSec re-implementation~\cite{tong2021facesec} (Adv-Glasses) and NatMask~\cite{xie2025natmask}. Fawkes runs under the DSSIM budget of its high-protection mode and LowKey under an $\ell_\infty$ budget of $0.05$. AEGIS runs in its recommended region-adaptive variant with a~base budget of $0.2$; the remaining methods use their defaults.

\subsection{Comparison with prior methods}
\label{sec:exp:main}

\begin{table}[t]
  \centering
  \small
  \setlength{\tabcolsep}{4pt}
  \caption{Protection under leave-one-out transfer: each column group is the held-out recognizer, unseen during optimization. PR: fraction of subjects whose frontal render falls below the recognizer's threshold against the verification photograph at a~false-accept rate of $10^{-3}$; margin: mean cosine similarity minus threshold, negative when protected; Re@50: fraction of subjects retrieved among the 50 nearest of $\sim$10k gallery identities, which measures exposure to a~database search even below the verification threshold; VRL-AUC and op-leak: identity leakage over a~$9\times9$ grid of views. Mean PR, Re@50, VRL-AUC and op-leak are means over the four folds. Groups: controls, accessory-based, image-space and face-surface methods. ``--'': not applicable.}
  \label{tab:main}
  \adjustbox{max width=\textwidth}{
  \begin{tabular}{@{}l l cc cc cc cc c c cc@{}}
    \toprule
    & & \multicolumn{2}{c}{FaceNet} & \multicolumn{2}{c}{MobileFace} & \multicolumn{2}{c}{IRSE50} & \multicolumn{2}{c}{IR152} & Mean & & \multicolumn{2}{c}{Viewpoint} \\
    \cmidrule(lr){3-4} \cmidrule(lr){5-6} \cmidrule(lr){7-8} \cmidrule(lr){9-10} \cmidrule(lr){11-11} \cmidrule(lr){13-14}
    & Method                                                    & PR$\uparrow$ & margin$\downarrow$ & PR$\uparrow$ & margin$\downarrow$ & PR$\uparrow$ & margin$\downarrow$ & PR$\uparrow$ & margin$\downarrow$ & PR$\uparrow$ & Re@50$\downarrow$ & VRL-AUC$\downarrow$ & op-leak$\downarrow$ \\
    \midrule
    \multirow{3}{*}{\rotatebox[origin=c]{90}{\scriptsize Ctrl.}}
    & Unmodified avatar                                         & 0.00         & +0.382             & 0.00         & +0.452             & 0.00         & +0.502             & 0.00         & +0.520             & 0.00         & 1.00              & 0.658               & 1.00 \\
    & Plain accessory                                           & 0.02         & +0.219             & 0.02         & +0.216             & 0.00         & +0.332             & 0.00         & +0.355             & 0.01         & 1.00              & 0.366               & 0.95 \\
    & Random-color accessory                                    & 0.00         & +0.252             & 0.02         & +0.215             & 0.00         & +0.308             & 0.00         & +0.390             & 0.00         & 1.00              & 0.410               & 0.97 \\
    \midrule
    \multirow{3}{*}{\rotatebox[origin=c]{90}{\scriptsize Accessory}}
    & Adv-Glasses~\cite{sharif2016accessorize, tong2021facesec} & 0.16         & +0.116             & 0.11         & +0.099             & 0.02         & +0.233             & 0.00         & +0.308             & 0.07         & 0.99              & --                  & -- \\
    & NatMask~\cite{xie2025natmask}                             & 0.40         & $-$0.012           & 0.66         & $-$0.033           & 0.23         & +0.067             & 0.13         & +0.172             & 0.35         & 0.93              & 0.154               & 0.69 \\
    & \ours{}                                                   & 0.92         & $-$0.167           & 0.92         & $-$0.160           & 0.50         & $-$0.003           & 0.13         & +0.131             & 0.62         & 0.63              & 0.096               & 0.50 \\
    \midrule
    \multirow{4}{*}{\rotatebox[origin=c]{90}{\scriptsize Image-space}}
    & Fawkes~\cite{shan2020fawkes}                              & 0.90         & $-$0.252           & 0.97         & $-$0.221           & 0.89         & $-$0.154           & 0.98         & $-$0.212           & 0.94         & 0.21              & --                  & -- \\
    & LowKey~\cite{cherepanova2021lowkey}                       & 0.77         & $-$0.124           & 0.95         & $-$0.182           & 0.84         & $-$0.107           & 0.94         & $-$0.160           & 0.88         & 0.41              & --                  & -- \\
    & CLIP2Protect~\cite{shamshad2023clip2protect}              & 0.71         & $-$0.094           & 0.63         & $-$0.082           & 0.48         & +0.008             & 0.61         & $-$0.029           & 0.61         & 0.65              & --                  & -- \\
    & WeakDiffPure~\cite{salar2025weakdiffpure}                 & 0.97         & $-$0.332           & 1.00         & $-$0.317           & 1.00         & $-$0.276           & 0.97         & $-$0.173           & 0.98         & 0.07              & --                  & -- \\
    \midrule
    \multirow{2}{*}{\rotatebox[origin=c]{90}{\scriptsize \shortstack{Face-\\surface}}}
    & Protego~\cite{wang2026protego}                            & 0.90         & $-$0.277           & 0.89         & $-$0.236           & 0.79         & $-$0.155           & 0.66         & $-$0.076           & 0.81         & 0.35              & 0.282               & 0.87 \\
    & AEGIS~\cite{wolkiewicz2025aegis}                          & 1.00         & $-$0.300           & 1.00         & $-$0.330           & 1.00         & $-$0.322           & 0.97         & $-$0.169           & 0.99         & 0.06              & 0.005               & 0.05 \\
    \bottomrule
  \end{tabular}}
\end{table}

Tables~\ref{tab:main} and~\ref{tab:quality} show that \ours{} achieves a~mean PR of $0.62$ while modifying $8.4\%$ of visible face pixels, the smallest area among protection methods. It outperforms accessory-based NatMask ($0.35$ PR, $41.8\%$ modified area) and Adv-Glasses ($0.07$ PR), and matches CLIP2Protect ($0.61$ PR), which modifies $75.4\%$ of the face. Other face-modifying methods achieve PRs of $0.81$--$0.99$ while altering $52$--$90\%$ of the face. Accessory-based methods, including \ours{}, are more sensitive to the held-out recognizer than face-modifying methods.

\paragraph{Protection.}
Unmodified avatars verify as their subjects across all recognizers, whereas plain and random-color accessories protect at most one of 62 subjects per recognizer. Thus, \ours{}'s protection results from optimization rather than occlusion. Among accessory-based methods, \ours{} achieves the strongest protection in every fold, reducing verification similarity by $0.04$--$0.16$ relative to NatMask. Adv-Glasses reaches at most $0.16$ PR in any fold. Compared with face-modifying methods, the standing of \ours{} depends on the held-out recognizer. On FaceNet and MobileFace, \ours{} matches Protego's PR ($0.92$ against $0.90$ and $0.89$, respectively) while modifying $8.4\%$ rather than $52.4\%$ of the face. On IRSE50 and IR152, its PR drops to $0.50$ and $0.13$, respectively, below all face-modifying methods except CLIP2Protect on IRSE50 ($0.48$). Seven of nine methods, including \ours{}, achieve their lowest or second-lowest protection when IR152 is held out. Sec.~\ref{sec:exp:analysis} examines this fold and the facial regions exploited by the recognizers. Tables~\ref{tab:supp:retrieval} and~\ref{tab:supp:vrl} in the appendix break the retrieval and viewpoint columns of Table~\ref{tab:main} down by held-out recognizer; their means over the four folds are the values of Table~\ref{tab:main}. For \ours{}, both follow the fold dependence of the verification results: Re@50 ranges from $0.32$ on MobileFace to $0.98$ on IR152, and op-leak from $0.16$ to $0.92$. Identification follows verification: method rankings by Re@50 agree with those by mean margin. \ours{} achieves the lowest Re@50 among accessory-based methods ($0.63$), also below CLIP2Protect ($0.65$).

\begin{figure}[t]
  \centering
  \begin{minipage}[b]{0.49\textwidth}\centering
  \includegraphics[width=\linewidth,trim=0 131.0bp 0 0,clip]{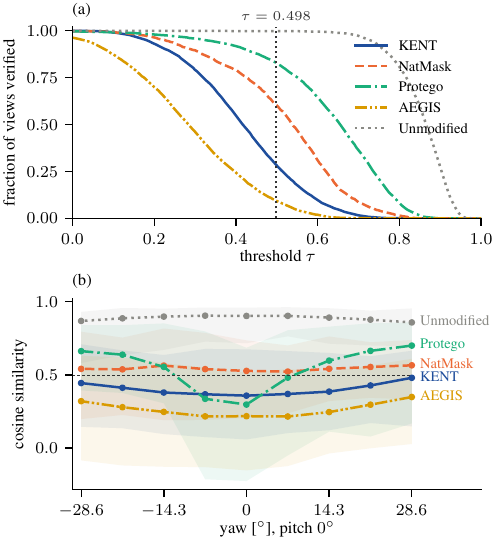}
\end{minipage}\hfill
\begin{minipage}[b]{0.49\textwidth}\centering
  \includegraphics[width=\linewidth,trim=0 0 0 131.5bp,clip]{figures/vrl.pdf}
\end{minipage}
  \caption{Leakage across viewpoints (held-out recognizer: FaceNet). (a) Fraction of the $9\times9$ views verified as the subject as a~function of the threshold, for each pose-renderable method and the unmodified avatar. (b) Held-out cosine similarity to the subject's prototype over yaw at zero pitch, mean over subjects with the min--max range shaded. Dashed: calibrated threshold.}
  \label{fig:vrl}
\end{figure}

\begin{figure}[t]
  \centering
  \begin{subfigure}[b]{0.49\textwidth}
    \centering
    \includegraphics[height=200pt]{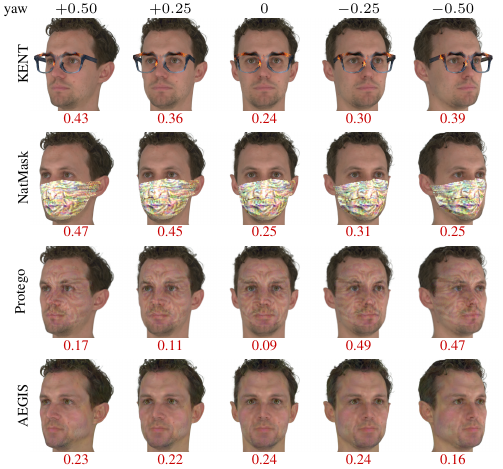}
    \caption{}
    \label{fig:yaw}
  \end{subfigure}\hfill
  \begin{subfigure}[b]{0.49\textwidth}
    \centering
    \includegraphics[height=200pt]{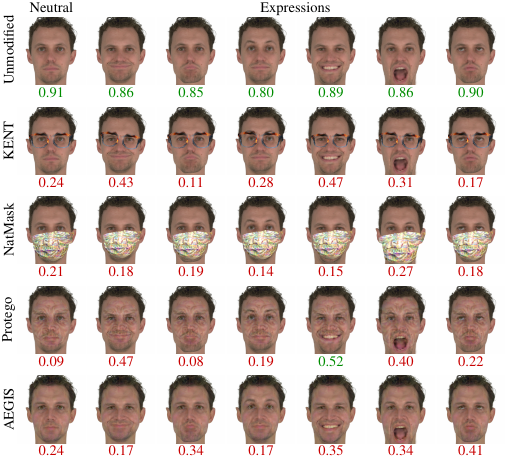}
    \caption{}
    \label{fig:expr}
  \end{subfigure}
  \caption{(a)~One subject over yaw at zero pitch for the pose-renderable methods (held-out recognizer: FaceNet). Under each frame: cosine similarity to the subject's prototype. Green: verified as the subject; red: not verified ($\tau = 0.498$). (b)~One subject at the frontal pose under the neutral expression and six expressions of a~shared expression sequence, for the unmodified avatar and the pose-renderable methods (same conventions as (a)). The NatMask and Protego perturbations are registered to the neutral frontal face and warped onto each frame by facial landmarks.}
  \label{fig:yawexpr}
\end{figure}

\paragraph{Protection across viewpoints.}
Among pose-renderable methods, \ours{} yields lower identity leakage than NatMask and Protego, but higher leakage than AEGIS, which perturbs the entire avatar. Their respective VRL-AUC values are $0.096$, $0.154$, $0.282$ and $0.005$. The plain accessory reduces VRL-AUC from $0.658$ to $0.366$ but leaves op-leak at $0.95$. Optimization further reduces these metrics to $0.096$ and $0.50$, respectively. Figure~\ref{fig:vrl} details the leakage of Table~\ref{tab:main} on the FaceNet fold: for each pose-renderable method it plots the leakage curve over the $9\times9$ grid (a) and the held-out cosine similarity to the subject's prototype over yaw (b). At zero pitch, the mean similarity of \ours{} is lowest at the frontal pose ($0.36$) and rises to $0.44$--$0.48$ at the largest yaw, below the threshold of $0.498$ over the whole range, whereas that of NatMask stays nearly flat above it ($0.52$--$0.57$). Protego is strongest at the frontal pose ($0.30$) and rises to $0.66$--$0.70$ at the largest yaw. AEGIS stays lowest over the whole range ($0.22$--$0.35$), rising toward the largest yaw. Because the perturbations of \ours{} and AEGIS reside in the avatar's Gaussians and the texture of Protego is rendered through the tracked FLAME geometry, the oblique views of these three methods are exact renders; the oblique NatMask views re-render its mask on a~face mesh reconstructed from the frontal image and register it to the render by facial landmarks, which is approximate at large yaw. Figure~\ref{fig:yaw} shows one subject over yaw at zero pitch with FaceNet held out.

\paragraph{Protection across expressions.}
Figure~\ref{fig:expr} shows the same subject under facial expressions at the frontal pose. On the 10-subject subset, over a~shared expression sequence of $141$ frames at the frontal pose, \ours{} is verified as the subject on $0.43$ of the frames (AUC $0.087$), against $0.64$ for NatMask, $0.46$ for Protego and $0.04$ for AEGIS, and $1.00$ and $0.96$ for the unmodified avatar and the plain accessory (four-fold means). The perturbation of \ours{} adds no temporal inconsistency beyond that of the accessory: the SSIM between consecutive frames is $0.915$ against $0.918$ for the plain accessory, and the flow-aligned warping error~\cite{lai2018learning} is $0.0078$ against $0.0079$; the unmodified avatar reaches $0.952$ and $0.0046$, and AEGIS stays closest to it ($0.949$ and $0.0047$). The values of NatMask and Protego come from their landmark-warped composites and are approximate.

\begin{table}[t]
  \centering
  \small
  \setlength{\tabcolsep}{3.5pt}
  \caption{Visual quality of the protected frontal render on the face crop, against the unmodified avatar without accessory (mean over subjects and folds). Mod-area as a~share of visible face pixels; KID $\times100$ against the subjects' real photographs.}
  \label{tab:quality}
  \begin{tabular*}{\textwidth}{@{\extracolsep{\fill}}l c c c c c@{}}
    \toprule
    Method                 & mod-area [\%]$\downarrow$ & SSIM$\uparrow$ & PSNR$\uparrow$ & LPIPS$\downarrow$ & KID$\downarrow$ \\
    \midrule
    Unmodified avatar      & 0                         & 1              & --             & 0                 & 5.0 \\
    Plain accessory        & 6.6                       & 0.952          & 26.5           & 0.095             & 15.0 \\
    Random-color accessory & 6.5                       & 0.956          & 30.4           & 0.080             & 17.1 \\
    \midrule
    Adv-Glasses            & 10.8                      & 0.945          & 28.3           & 0.124             & 21.4 \\
    NatMask                & 41.8                      & 0.828          & 18.0           & 0.186             & 35.6 \\
    \ours{}                & 8.4                       & 0.950          & 28.1           & 0.099             & 19.3 \\
    \midrule
    Fawkes                 & 70.6                      & 0.940          & 31.0           & 0.111             & 10.4 \\
    LowKey                 & 70.2                      & 0.934          & 34.2           & 0.065             & 6.5 \\
    CLIP2Protect           & 75.4                      & 0.901          & 24.2           & 0.072             & 4.9 \\
    WeakDiffPure           & 70.0                      & 0.945          & 31.2           & 0.042             & 5.3 \\
    \midrule
    Protego                & 52.4                      & 0.941          & 35.4           & 0.079             & 11.7 \\
    AEGIS                  & 89.8                      & 0.969          & 35.9           & 0.030             & 5.5 \\
    \bottomrule
  \end{tabular*}
\end{table}

\paragraph{Visual quality.}
The accessory accounts for most of the image-quality change: the plain accessory yields SSIM $0.952$ and LPIPS $0.095$, close to \ours{} ($0.950$ and $0.099$, respectively, Table~\ref{tab:quality}). \ours{} ranks second in SSIM after AEGIS, but below five of six face-modifying methods in PSNR and LPIPS, which average a~squared difference and therefore penalize a~change concentrated on the accessory more than one spread over the face. KID is also strongly affected by the accessory, which is absent from the subjects' real photos. It rises from $5.0$ to $15.0$ with the plain accessory and to $19.3$ with \ours{}. Adv-Glasses and NatMask reach $21.4$ and $35.6$, whereas CLIP2Protect and WeakDiffPure, which use photographic priors to regenerate faces, remain close to the unmodified avatar ($4.9$ and $5.3$). Figure~\ref{fig:qualitative} and Fig.~\ref{fig:qualitative_supp} in the appendix show representative renders for all methods.

\begin{figure}[t]
  \centering
  \includegraphics[width=\textwidth]{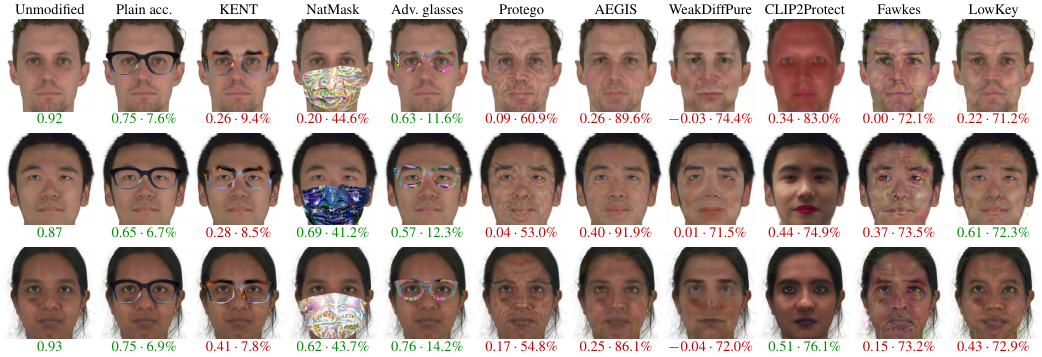}
  \caption{Protected frontal renders for three subjects and every compared method (held-out recognizer: FaceNet). Under each render: cosine similarity to the verification photograph and modified area. Green: verified as the subject; red: not verified ($\tau = 0.498$).}
  \label{fig:qualitative}
\end{figure}

\subsection{User study}
\label{sec:user_study}

\newcommand{\NForms}{six}
\newcommand{\NAvatars}{six}
\newcommand{\NScreens}{16}
\newcommand{\NMosScreens}{11}

\newcommand{\NRecruited}{104}
\newcommand{\NFinal}{72}
\newcommand{\NPerForm}{12}
\newcommand{\PctFemale}{43\%}
\newcommand{\AgeModal}{21--35}
\newcommand{\PctAgeModal}{65\%}
\newcommand{\NLowReal}{eight}

\newcommand{\NTiedScreens}{4}
\newcommand{\NRankScreens}{360}
\newcommand{\PctTiedScreens}{1.1\%}
\newcommand{\NTiedPeople}{four}
\newcommand{\Reliability}{.99}

\newcommand{\MReal}{3.71}      \newcommand{\CIReal}{3.49, 3.92}
\newcommand{\MVanG}{2.96}      \newcommand{\CIVanG}{2.69, 3.23}
\newcommand{\MVanM}{2.65}      \newcommand{\CIVanM}{2.39, 2.93}
\newcommand{\MOurs}{2.52}      \newcommand{\CIOurs}{2.28, 2.74}
\newcommand{\MNatMask}{2.21}   \newcommand{\CINatMask}{2.00, 2.42}
\newcommand{\MAEGIS}{1.57}     \newcommand{\CIAEGIS}{1.39, 1.76}
\newcommand{\MLowKey}{1.35}    \newcommand{\CILowKey}{1.21, 1.50}
\newcommand{\MWDP}{1.26}       \newcommand{\CIWDP}{1.15, 1.39}

\newcommand{\ORReal}{0.05}     \newcommand{\ORCIReal}{0.03, 0.08}      \newcommand{\pReal}{$<$\,.001}
\newcommand{\ORNatMask}{2.09}  \newcommand{\ORCINatMask}{1.20, 3.66}   \newcommand{\pNatMask}{.010}
\newcommand{\ORAEGIS}{18.0}    \newcommand{\ORCIAEGIS}{9.4, 34.6}      \newcommand{\pAEGIS}{$<$\,.001}
\newcommand{\ORLowKey}{47.5}   \newcommand{\ORCILowKey}{22.8, 99.2}    \newcommand{\pLowKey}{$<$\,.001}
\newcommand{\ORWDP}{74.0}      \newcommand{\ORCIWDP}{33.8, 162.0}      \newcommand{\pWDP}{$<$\,.001}
\newcommand{\SigmaParticipant}{2.04}

\newcommand{\DiffOursVanG}{\ensuremath{-0.44}}
\newcommand{\DiffCIOursVanG}{\ensuremath{-0.58}, \ensuremath{-0.30}}
\newcommand{\MinEquivOursVanG}{0.58}
\newcommand{\tOursVanG}{\ensuremath{-5.18}}  \newcommand{\dzOursVanG}{\ensuremath{-0.61}}

\newcommand{\DiffNatVanM}{\ensuremath{-0.44}}
\newcommand{\DiffCINatVanM}{\ensuremath{-0.69}, \ensuremath{-0.20}}
\newcommand{\MinEquivNatVanM}{0.69}
\newcommand{\tNatVanM}{\ensuremath{-3.01}}   \newcommand{\pNatVanM}{.004}  \newcommand{\dzNatVanM}{\ensuremath{-0.35}}
\newcommand{\DiffOfDiffs}{0.01}
\newcommand{\DiffOfDiffsCI}{\ensuremath{-0.31}, 0.33}
\newcommand{\dfDiffOfDiffs}{71}
\newcommand{\tDiffOfDiffs}{0.04}
\newcommand{\pDiffOfDiffs}{.966}

\newcommand{\NImgRankings}{216}
\newcommand{\WinOursImg}{57.3\%}    \newcommand{\WinCIOursImg}{48.8\%, 65.6\%}
\newcommand{\WinFaceSecImg}{15.1\%}
\newcommand{\WinNatMaskImg}{27.6\%}
\newcommand{\PLOursFaceSecImg}{.74}
\newcommand{\PLOursNatMaskImg}{.73}
\newcommand{\PLCIOursFaceSecImg}{.68, .79}
\newcommand{\PLCIOursNatMaskImg}{.65, .80}

\newcommand{\NVidRankings}{144}
\newcommand{\WinOursVid}{65.3\%}    \newcommand{\WinCIOursVid}{54.9\%, 75.7\%}
\newcommand{\PLOursAEGISVid}{.72}    \newcommand{\PLCIOursAEGISVid}{.61, .80}
\newcommand{\PLOursProtegoVid}{.93}  \newcommand{\PLCIOursProtegoVid}{.87, .96}
\newcommand{\PLOursNatMaskVid}{.87}  \newcommand{\PLCIOursNatMaskVid}{.82, .91}

\newcommand{\ChiPositionImg}{0.43}  \newcommand{\dfPositionImg}{2}  \newcommand{\pPositionImg}{.806}
\newcommand{\ChiPositionVid}{24.20} \newcommand{\dfPositionVid}{2}
\newcommand{\WinPosAVid}{44\%}      \newcommand{\WinPosCVid}{19\%}

\newcommand{\pShapiroOursVanG}{.002}  \newcommand{\pShapiroNatVanM}{< .001}  \newcommand{\pShapiroDoD}{.019}
\newcommand{\pWilcoxNatVanM}{.004}    \newcommand{\pWilcoxDoD}{.706}
\newcommand{\pScreenOrder}{.083}
\newcommand{\ORNatMaskScreen}{2.08}   \newcommand{\pNatMaskScreen}{.011}
\newcommand{\ORNatMaskNoLowReal}{2.00} \newcommand{\pNatMaskNoLowReal}{.019}
\newcommand{\NImgTied}{4}

\newcommand{\NPlanned}{60}
\newcommand{\dzPlanned}{0.37}     
\newcommand{\dzSens}{0.34}       
\newcommand{\dzSensHolm}{0.41}   
\newcommand{\MDECost}{0.24}      
\newcommand{\MDEDoD}{0.46}        
\newcommand{\MDEImg}{12}          
\newcommand{\MDEVid}{15} 

\newcommand{\WinNatMaskVid}{12.5\%}
\newcommand{\WinProtegoVid}{6.9\%}
\newcommand{\WinAEGISVid}{39.6\%}

To measure how natural protected avatars appear to observers, we conducted a~perceptual study with \NFinal{} participants (design and analysis below; further robustness checks in Sec.~\ref{sec:supp:usrobust}).

\paragraph{Participants and ethics.}
We recruited \NRecruited{} adult volunteers directly, with the study estimated to take 8--9 minutes. Participants provided consent by proceeding to the questionnaire and could withdraw at any time; only complete responses were analyzed. Due to the uncontrolled nature of collecting responses, we balanced the forms by analyzing the first \NPerForm{} complete responses to each form, ordered by submission time, giving $\mathit{N} = \NFinal{}$. No participant was excluded. The sample was \PctFemale{} female, 54\% male, and 3\% undisclosed, and \PctAgeModal{} were 21--35 years old. Most were slightly (40\%) or moderately (22\%) familiar with 3D avatars and virtual environments. To avoid biasing naturalness judgments, the study was introduced as a study of how natural avatars look for self-presentation. The study did not require ethics committee review under our institution's regulations, as it was anonymous and collected no personal or sensitive data.

\paragraph{Sample size.}
We planned to recruit $\mathit{N} = \NPlanned{}$ participants, providing 80\% power to detect a small-to-medium paired effect ($d_z = \dzPlanned{}$) at $\alpha = .05$. To assess the sensitivity of our final sample, we followed \cite{lakens2022sample} and calculated the smallest effects detectable with 80\% power given the final sample of $\mathit{N} = \NFinal{}$. These correspond to $d_z = \dzSens{}$ at $\alpha = .05$ and $d_z = \dzSensHolm{}$ at the strictest Holm-adjusted threshold ($\alpha = .01$). In terms of our outcome measures, these thresholds correspond to \MDECost{} rating points for texture cost and approximately \MDEImg{} (images) and \MDEVid{} (videos) percentage points above chance for first-place rates.

\paragraph{Stimuli and procedure.}
We used \NAvatars{} avatars to generate the stimuli. Each form comprised \NScreens{} screens, presented in a fixed order, with one question per screen. The first phase (\NMosScreens{} screens) involved individual naturalness ratings: participants viewed one avatar image per screen and rated its overall naturalness (``How natural does this avatar look overall?'') on a 5-point scale (1 = \emph{not at all natural}, 5 = \emph{completely natural}). The conditions included the unmodified avatar, shown unlabeled, \ours{}, plain glasses, a plain mask, NatMask, AEGIS, LowKey, and WeakDiffPure. To assess rating consistency, the unmodified avatar, \ours{}, and plain glasses were each presented on two different avatars, while all other conditions appeared once. Each plain accessory is the unoptimized counterpart of its protected accessory, rendered with the same setup and pose.

In the second and third phases, participants compared protected variants against the unmodified avatar, ranking them from most to least natural relative to the unmodified avatar. The image-ranking phase (3 screens) covered three accessory-based methods (\ours{}, Adv-Glasses, and NatMask). The video-ranking phase (2 screens) covered four pose-renderable methods (\ours{}, Protego, NatMask, and AEGIS), presented as looping videos. These methods were arranged into four triples, such that each appeared three times and occupied each of the three positions once.

Across the six forms, we rotated the avatar assigned to each condition, the order of the rating screens, and the positions of the variants in the image rankings, ensuring that all six possible orderings of the three image variants appeared equally often. Participants were instructed to assign a different rank to each variant, although the form did not enforce this constraint.

\paragraph{Statistical analysis.}
The analysis addresses three questions. (i)~Is \ours{} rated more natural than competing methods? (ii)~Does this advantage come at the cost of a~less natural-looking adversarial texture? (iii)~Do participants also prefer \ours{} when comparing methods side by side? The first two questions are the primary analyses. The third uses an~independent response format and provides converging evidence.

\textit{(i) Naturalness ratings.}
Ratings are ordinal, so we fitted a~cumulative link mixed model with condition and avatar as fixed effects and a~random intercept for participant. We treated avatar as a~fixed effect because six avatars are too few to reliably estimate a~variance component. We report odds ratios ($\mathit{OR}$) with 95\% CIs, where $\mathit{OR} > 1$ means that \ours{} was rated more natural.

\textit{(ii) Texture cost.}
Each protected accessory was paired with its unoptimized plain counterpart, rendered with the same setup and pose. The difference in ratings therefore isolates the effect of the optimized perturbation, which we call the texture cost although for \ours{} it also includes the optimized Gaussian geometry. We computed this cost per participant (\ours{} vs.\ plain glasses, NatMask vs.\ plain mask) and tested both costs and their difference using paired \textit{t}-tests. Because the paired differences depart from normality, we also report Wilcoxon signed-rank tests (Sec.~\ref{sec:supp:usrobust}).

\textit{(iii) Rankings.}
We decomposed each ranking into its three pairwise comparisons and fitted a~Bradley--Terry logistic regression~\cite{azari2013gmm}, including screen position as a~covariate and clustering standard errors by participant. Ties counted as half a~win for each method. We report the probability that \ours{} is ranked above each competitor and the share of screens on which each method ranked first, averaged over participants. We tested first-place rates against chance (1/3) using a~Wilcoxon signed-rank test.

\textit{Multiple comparisons.}
We applied Holm correction within each phase. In the rating phase, this covered the unmodified avatar and the four protection methods. All tests were two-sided, with $\alpha = .05$.

\begin{figure}[t]
\centering
\includegraphics[width=0.65\linewidth]{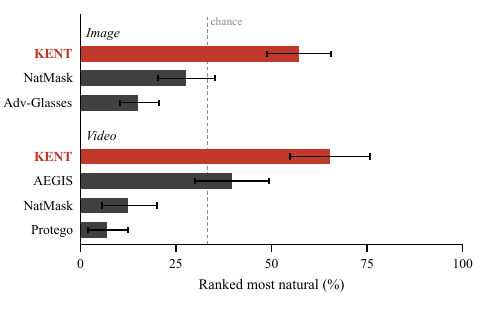}
\caption{\ours{} is ranked first most often, in images and video. Share of
user-study screens on which each method was ranked most natural, averaged over
participants, with 95\% CIs. Dashed line, chance (33\%).}
\label{fig:us_ranking}
\end{figure}

\paragraph{Results.}
The $\mathit{N} = \NFinal{}$ participants rated single avatars on a~five-point scale and ranked three accessory-based (images) or pose-renderable (videos) variants of the same avatar. \ours{} is rated more natural than each of the four compared methods (Table~\ref{tab:mos}; all $p_{\text{Holm}} \leq \pNatMask{}$), with NatMask rated closest to it ($\mathit{OR} = \ORNatMask{}$, 95\% CI [\ORCINatMask{}]). Relative to the plain accessory, the adversarial texture lowers the rating by a~comparable amount for the glasses of \ours{} and for the mask of NatMask (\DiffOfDiffs{}, $p = \pDiffOfDiffs{}$), which suggests that \ours{} is rated above NatMask because glasses are less intrusive than a~face mask. In the ranking task, \ours{} is ranked most natural more often than chance ($33\%$) among images (\WinOursImg{}) and among videos (\WinOursVid{}), and it is preferred over every compared method, with Bradley--Terry pairwise preference probabilities from \PLOursAEGISVid{} to \PLOursProtegoVid{} (all $p_{\text{Holm}} < .001$; Fig.~\ref{fig:us_ranking}).

\begin{table}[t]
  \setlength{\tabcolsep}{3pt}
  \centering
  \caption{Naturalness ratings of the user study on a~scale from 1 (\emph{not at all natural}) to 5 (\emph{completely natural}), as means with participant-bootstrap 95\% CIs, and odds ratios (\textit{OR}) of \ours{} against each condition from the cumulative link mixed model; $\mathit{OR} > 1$ means that \ours{} was rated more natural than the row condition.}
  \label{tab:mos}
  \small
  \begin{tabular*}{\textwidth}{@{\extracolsep{\fill}}lccc@{}}
    \toprule
    Condition         & \textit{M} [95\% CI]       & \textit{OR} [95\% CI]         & $p_{\text{Holm}}$ \\
    \midrule
    Unmodified avatar & \MReal{} [\CIReal{}]       & \ORReal{} [\ORCIReal{}]       & \pReal{} \\
    Plain glasses & \MVanG{} [\CIVanG{}] & \multicolumn{2}{c}{paired contrast, Fig.~\ref{fig:us_rating}} \\
    Plain mask & \MVanM{} [\CIVanM{}] & \multicolumn{2}{c}{paired contrast, Fig.~\ref{fig:us_rating}} \\
    \textbf{\ours{}}  & \MOurs{} [\CIOurs{}]       & --                            & -- \\
    NatMask           & \MNatMask{} [\CINatMask{}] & \ORNatMask{} [\ORCINatMask{}] & \pNatMask{} \\
    AEGIS             & \MAEGIS{} [\CIAEGIS{}]     & \ORAEGIS{} [\ORCIAEGIS{}]     & \pAEGIS{} \\
    LowKey            & \MLowKey{} [\CILowKey{}]   & \ORLowKey{} [\ORCILowKey{}]   & \pLowKey{} \\
    WeakDiffPure      & \MWDP{} [\CIWDP{}]         & \ORWDP{} [\ORCIWDP{}]         & \pWDP{} \\
    \bottomrule
  \end{tabular*}
\end{table}

\begin{figure}[t]
\centering
\begin{minipage}[b]{0.49\textwidth}\centering
  \includegraphics[width=\linewidth,trim=0 117.5bp 0 0,clip]{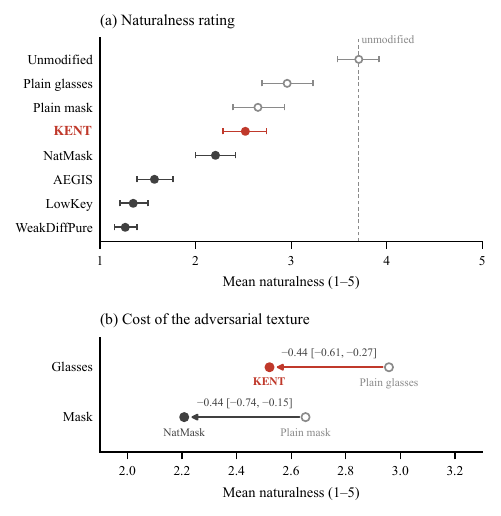}
\end{minipage}\hfill
\begin{minipage}[b]{0.49\textwidth}\centering
  \includegraphics[width=\linewidth,trim=0 0 0 131bp,clip]{figures/fig_us_rating.pdf}
\end{minipage}
\caption{\ours{} is rated the most natural protection method ($\mathit{N} = \NFinal{}$, 95\% CIs). (a)~Mean naturalness per condition. Dashed line, unmodified avatar. (b)~Texture cost. Arrows run from the plain accessory (open) to the same accessory with its adversarial texture (filled), labeled with the mean paired difference [95\% CI].}
\label{fig:us_rating}
\end{figure}

Compared with plain glasses, \ours{} received ratings lower by \DiffOursVanG{} points (95\% CI [\DiffCIOursVanG{}]), $\mathit{t}(71) = \tOursVanG{}$, $p < .001$, $d_z = \dzOursVanG{}$. NatMask also received lower ratings than the plain mask, by \DiffNatVanM{} points (95\% CI [\DiffCINatVanM{}]), $\mathit{t}(71) = \tNatVanM{}$, $p = \pNatVanM{}$, $d_z = \dzNatVanM{}$. The difference between the two texture costs was \DiffOfDiffs{} points (95\% CI [\DiffOfDiffsCI{}]), $\mathit{t}(\dfDiffOfDiffs{}) = \tDiffOfDiffs{}$, $p = \pDiffOfDiffs{}$ (Fig.~\ref{fig:us_rating}b). Because the CI excludes differences larger than about a~third of a~scale point, the two textures lower naturalness by a~comparable amount.

In images, \ours{} ranked first on \WinOursImg{} of screens (95\% CI [\WinCIOursImg{}]), compared with \WinFaceSecImg{} for Adv-Glasses and \WinNatMaskImg{} for NatMask. In videos, \ours{} ranked first on \WinOursVid{} of the screens showing it (95\% CI [\WinCIOursVid{}]), compared with {\WinNatMaskVid{} for NatMask, \WinProtegoVid{} for Protego and \WinAEGISVid{} for AEGIS.

The pairwise comparisons show how consistently participants preferred \ours{} over individual competitors. In images, the probability that \ours{} was ranked above Adv-Glasses was \PLOursFaceSecImg{} [\PLCIOursFaceSecImg{}], and above NatMask it was \PLOursNatMaskImg{} [\PLCIOursNatMaskImg{}]. In videos, the corresponding probabilities were \PLOursAEGISVid{} [\PLCIOursAEGISVid{}] against AEGIS, \PLOursNatMaskVid{} [\PLCIOursNatMaskVid{}] against NatMask, and \PLOursProtegoVid{} [\PLCIOursProtegoVid{}] against Protego. All pairwise preferences were significant after Holm correction ($p_{\text{Holm}} < .001$).

We also examined whether screen position influenced the rankings. It had no detectable effect in images, $\chi^2(\dfPositionImg{}) = \ChiPositionImg{}$, $p = \pPositionImg{}$. In videos, however, the left-most variant was ranked first more often than the right-most (\WinPosAVid{} vs.\ \WinPosCVid{}), $\chi^2(\dfPositionVid{}) = \ChiPositionVid{}$, $p < .001$. Since each method appeared equally often in each position, this bias favored no particular method, and the Bradley--Terry estimates include screen position as a~covariate.

\subsection{Where protection transfers}
\label{sec:exp:analysis}
\paragraph{Difficulty of the IR152 fold.}
For seven of the nine methods, \ours{} included, protection is lowest or second-lowest when IR152 is the held-out recognizer (Table~\ref{tab:main}). For \ours{}, the identity gradient of IR152 with respect to the accessory parameters is nearly orthogonal to those of the other three recognizers (cosines of $+0.09$ with IRSE50, $0.00$ with MobileFace and $+0.03$ with FaceNet, logged in runs with IR152 among the surrogates), whereas IRSE50 and MobileFace agree more with each other ($+0.39$). The surrogates of the IR152 fold therefore contribute only a~weak component along the direction that reduces IR152, which is consistent with the smallest reduction by optimization of the four folds: optimization lowers the IR152 margin of the plain accessory by $0.22$, against $0.34$--$0.39$ on the other folds. Two further observations concern IR152 itself. IR152 has the most concentrated impostor distribution of the four recognizers (LFW impostor standard deviation $\sigma_{\mathrm{imp}}=0.068$ against $0.094$--$0.155$), so the margin of the unmodified avatar, $+0.520$, amounts to $7.6$ impostor standard deviations, against $2.5$--$5.3$ for the other recognizers. This alone does not make IR152 hard to reach: the image-space cloaks Fawkes and LowKey, which perturb the whole face, reach PRs of $0.98$ and $0.94$ against it, among their highest. For \ours{}, the difficulty therefore lies in how IR152 responds to the accessory: in the leave-one-out runs in which IR152 is a~surrogate, it is the surrogate that ends the optimization closest to its threshold (similarity $0.20$ against a~threshold of $0.256$).

\paragraph{Recognizer saliency.}
For three of the four recognizers, protection transfers less to subjects for whom the recognizer relies more on the lower face, which the glasses do not cover. Figure~\ref{fig:saliency} shows this with CorrRISE~\cite{lu2024corrrise} saliency of the four recognizers on unmodified avatars. For each held-out recognizer, the subjects are split into thirds by the margin of \ours{}, and the saliency of the least- and best-protected thirds is compared. For IR152, IRSE50 and MobileFace, the least-protected subjects are those for which the recognizer relies less on the upper face, where the glasses sit, and more on the uncovered lower face: the share of saliency on the glasses frame falls by $1.8$--$3.2$ percentage points, and for MobileFace the share on the eyes behind the lenses by $8.6$, while the share on the mouth rises by $4.5$--$9.0$, with further increases on the nose for IR152 ($3.0$) and on the chin and jaw for MobileFace ($5.1$; uncorrected Mann-Whitney $p<0.05$ for each of these differences). For FaceNet, no region differs significantly between the two thirds. The least-protected subjects start from a~higher margin on the unmodified avatar ($0.39$--$0.56$ against $0.36$--$0.47$ for the best-protected third) but also gain less from optimization ($0.18$--$0.29$ against $0.30$--$0.49$ relative to the plain accessory), so their weaker protection is not only a~harder starting point. IR152 also places a~larger share of its saliency on the nose than the other recognizers in the best-protected third ($17\%$ against $6$--$13\%$), and inside the accessory footprint its map departs from those of IRSE50 and MobileFace (Pearson $r$ $0.53$ and $0.51$, against $0.70$ between IRSE50 and MobileFace; the correlation with IR152 is lower in $48$ of $62$ subjects, Wilcoxon $p<10^{-4}$), which is consistent with the gradient misalignment reported in the IR152 analysis above. These results are consistent with the limit anticipated in Sec.~\ref{sec:method:setting}: an accessory alters only the pixels it covers, and a~recognizer whose discriminative features lie outside that region responds only weakly to its perturbation.

\paragraph{Combining accessories.}
We probe the coverage part of this explanation by placing the protected glasses and the separately protected face mask of Table~\ref{tab:ablation} on the same avatar without further optimization, which raises the modified area from $8.5\%$ for the glasses alone to $34.7\%$; this does not separate lower-face coverage from the larger modified area. The combination protects every subject on every fold, and its margin of $-0.476$ is below that of the glasses ($-0.053$) and of the face mask ($-0.138$) on every fold. Its protection combines two factors: in their plain form, the two accessories lower the margin of the unmodified avatar from $+0.468$ to $-0.051$ by occlusion, and their optimized perturbations lower it by a~further $0.425$. The face-modifying methods act on $52$--$90\%$ of the visible face, including the lower-face regions on which the least-protected subjects rely, which is consistent with their higher protection: the regions a~method can modify bound where it can influence the recognizer.

\begin{figure}[t]
  \centering
  \includegraphics[width=0.72\textwidth]{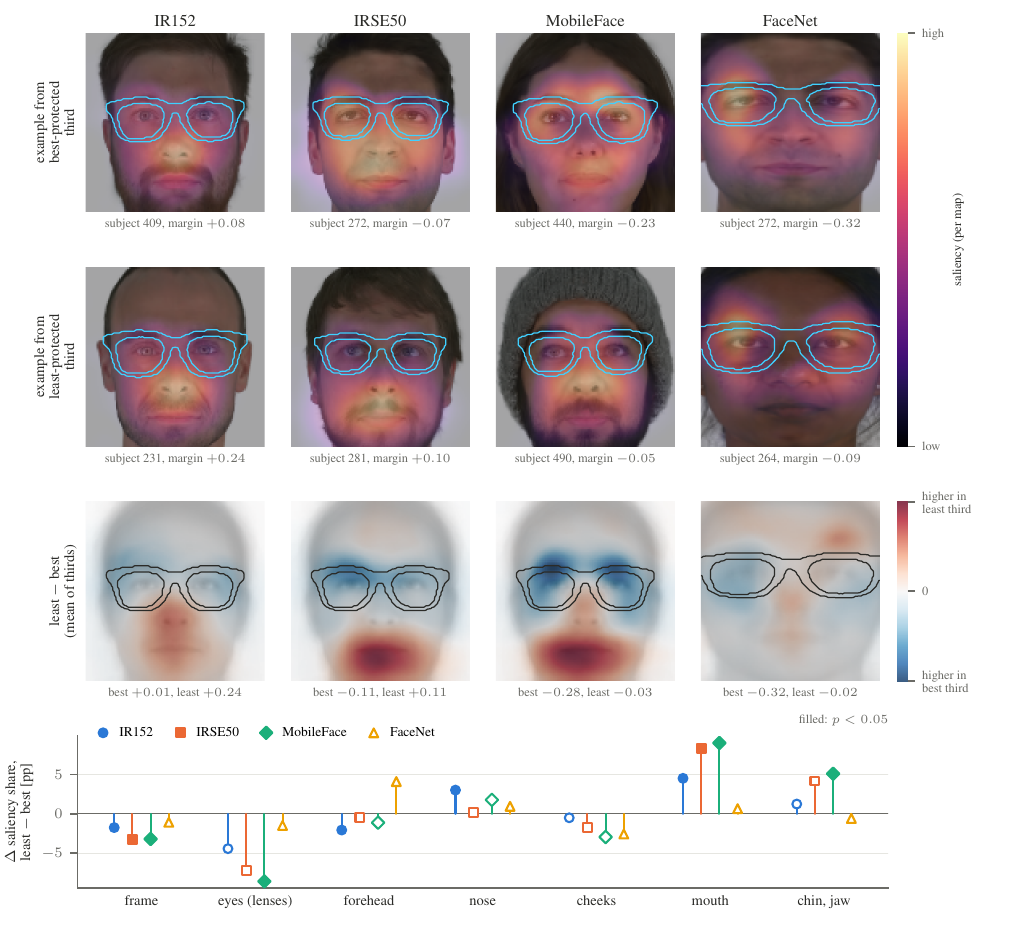}
  \caption{CorrRISE saliency of the held-out recognizer on unmodified avatars, contrasting the least-protected third of subjects with the best-protected third. Rows 1--2: for each recognizer, the subject of each third whose map is most correlated with its third's mean map, with its margin. Row 3: difference of the mean saliency maps over the mean aligned face, with the mean accessory outline and the mean margin of each third. Row 4: change in the share of saliency per face region; filled markers indicate $p<0.05$ (Mann-Whitney, $20$ against $20$ subjects). FaceNet uses a~bounding-box crop, so its mean outline and regions are approximate.}
  \label{fig:saliency}
\end{figure}

\subsection{Ablations}
\label{sec:exp:ablation}
We evaluate every variant of Table~\ref{tab:ablation} on a~fixed subset of 10 subjects, optimizing each avatar separately under the full leave-one-out protocol of Sec.~\ref{sec:exp:setup}. Per-fold margins for every variant are in Table~\ref{tab:supp:ablation} in the appendix.

\paragraph{Degrees of freedom.}
The first block of Table~\ref{tab:ablation} tests the geometric degrees of freedom defined in Sec.~\ref{sec:method:param}, starting with color-only optimization, as in prior adversarial Gaussian-scene methods~\cite{wolkiewicz2025aegis, lou2025pga}, here including view-dependent SH coefficients. Scale and rotation account for $0.071$ of the $0.092$ margin reduction over color alone. Position contributes $0.004$ and opacity, completing the full parameterization, adds $0.018$. Scale and rotation increase LPIPS by $0.009$ and the modified area from $6.8\%$ to $8.2\%$, suggesting that part of their protection gain stems from the larger footprint. Geometric freedom also broadens the achievable styles. For example, opacity makes the ``Ice'' prompt (Fig.~\ref{fig:prompts}) translucent, while rotation enables star-shaped ``Galaxy'' details. All subsequent experiments use the full parameterization.

\paragraph{Objective terms.}
The second block of Table~\ref{tab:ablation} ablates each appearance term in Eq.~\eqref{eq:total} and the growth bound in Sec.~\ref{sec:method:reg}, assessing their effects on appearance and protection. Removing the style term barely changes the margin ($-0.055$ vs.\ $-0.053$ for the full objective) but replaces stylization with adversarial texture (Fig.~\ref{fig:ablation}). The stylization score, defined as the CLIP similarity gain between the accessory region and style prompt relative to the unoptimized accessory, using a~ViT-L/14 encoder~\cite{radford2021clip} excluded from optimization, drops from $0.047$ to $0.012$.
Removing the content term, smoothness term or growth bound improves protection, reducing the margin by $0.044$, $0.038$ and $0.018$, respectively, but introduces distinct artifacts. Without content preservation, the accessory fragments into disconnected splats and LPIPS rises from $0.097$ to $0.127$. Without smoothness, per-Gaussian color noise creates high-contrast, multicolored speckle along the glasses frame, increasing high-frequency energy, measured as the mean absolute luminance Laplacian within the accessory footprint, from $0.099$ (unoptimized level) to $0.127$. Without the growth bound, the largest Gaussian reaches $6$--$15$ times its initial size, forming a~protruding spike.
\begin{figure}[t]
  \centering
  \includegraphics[width=\textwidth]{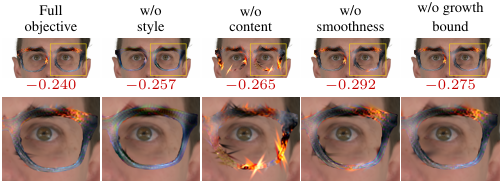}
  \caption{Objective ablation on one subject: the full objective and each term
removed in turn, labeled with the held-out (FaceNet) margin. Bottom: outlined
half of the glasses, enlarged.}
  \label{fig:ablation}
\end{figure}

\paragraph{Style prompts.}
The third block of Table~\ref{tab:ablation} evaluates the same glasses optimized under prompts varying in hue, brightness and texture. Across prompts, margins range from $-0.069$ (``Ice'') to $-0.053$ (``Fire''), while protection rates range from $0.65$ to $0.68$. Thus, users can select the appearance without sacrificing protection. Figure~\ref{fig:prompts} shows one result per prompt. We chose the four prompts of Table~\ref{tab:ablation} to differ in hue, brightness and amount of texture: ``Ice'' replaces the warm palette of ``Fire'' with a~cool one, ``Gold'' describes a~nearly uniform metallic surface with little texture, and ``Galaxy'' a~dark surface with fine multicolored detail. The comparison therefore tests whether protection depends on the color and texture that the prompt gives the accessory.

\begin{figure}[t]
  \centering
  \includegraphics[width=\textwidth]{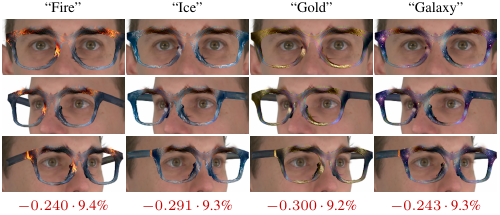}
  \caption{Four style prompts on the same glasses of one subject, cropped and
shown from three viewpoints. Bottom: held-out FaceNet margin and modified area
of the frontal render.}
  \label{fig:prompts}
\end{figure}

\paragraph{Style strength.}
Figure~\ref{fig:stylestrength} plots the margin against the stylization score defined under objective terms above as $\lambda_{\mathrm{sty}}$ varies over $\{0, 0.25, 0.5, 1\}$; the score's ViT-L/14 encoder is not used during optimization, so the score does not reward the optimized objective directly. The score rises from $0.012$ at $\lambda_{\mathrm{sty}}=0$ to $0.013$, $0.047$ and $0.050$ at $\lambda_{\mathrm{sty}}=0.25$, $0.5$ and $1$, while the margin stays between $-0.063$ and $-0.053$ with no monotonic trend. We set $\lambda_{\mathrm{sty}}=0.5$ by inspection of the renders (Fig.~\ref{fig:stylestrength}b): at $\lambda_{\mathrm{sty}}=1$ the style replaces the original colors of the accessory, while at $0.5$ the stylization is subtler and part of the original colors remains, at a~lower LPIPS ($0.097$ against $0.101$). $\lambda_{\mathrm{sty}}$ thus sets how much of the original appearance of the accessory is kept.

\begin{figure}[t]
  \centering
  \includegraphics[width=0.7\textwidth]{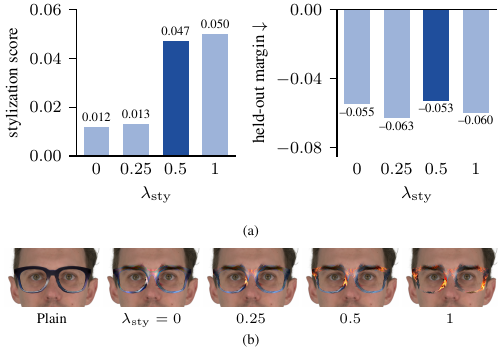}
  \caption{Style strength. (a) Stylization score and held-out margin (mean over the four folds) for each $\lambda_{\mathrm{sty}}$; the default setting is highlighted. (b) One subject at the frontal pose (held-out recognizer: FaceNet), with the plain accessory and the accessory protected at each $\lambda_{\mathrm{sty}}$; the default is $0.5$.}
  \label{fig:stylestrength}
\end{figure}

\paragraph{Accessories.}
The fourth block of Table~\ref{tab:ablation} replaces the main glasses with five separately optimized accessories under the ``Fire'' prompt: two alternative glasses, a~hat, a~surgical face mask and a~carnival mask. Protection depends more on the facial region an accessory covers than on its area. The carnival mask over the eyes and the face mask over the lower face achieve the lowest margins ($-0.237$ and $-0.138$), whereas the hat, despite covering the largest area ($35.4\%$), achieves the highest ($+0.025$). Figure~\ref{fig:accessories} shows the accessories on one subject. Each accessory is optimized with its class as the object prompt $p_{\mathrm{o}}$. The hat, the accessory with the highest margin, shows that protection against the surrogates does not predict transfer. On every fold, its mean margin against the three surrogates of the fold is lower than that of the main glasses, yet its held-out margin is higher (Table~\ref{tab:supp:ablation}), which is consistent with the dependence on the facial region the accessory occupies analyzed in Sec.~\ref{sec:exp:analysis}. 

\begin{figure}[t]
  \centering
  \includegraphics[width=\textwidth]{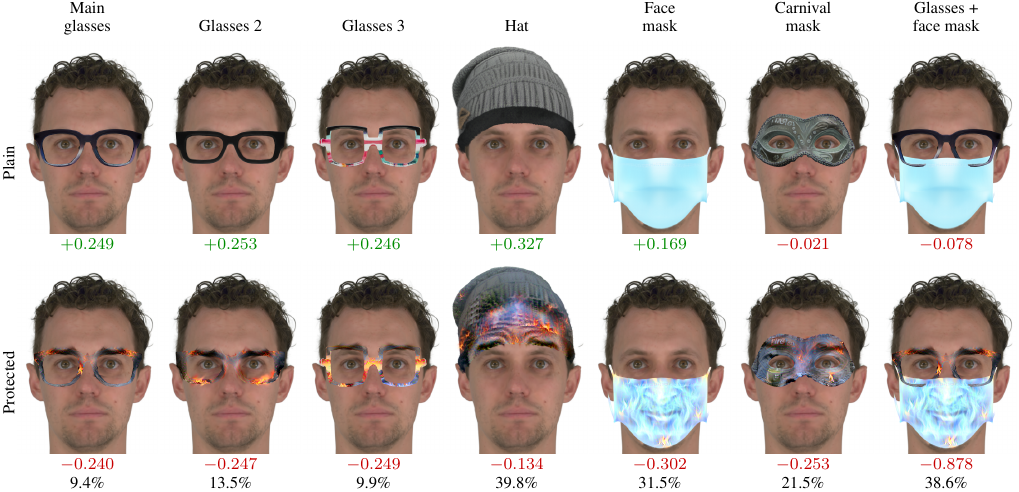}
  \caption{One subject with the main glasses, two other pairs of glasses, a~hat, a~face mask and a~carnival mask, and with the glasses and face mask placed together. Top: plain accessories. Bottom: accessories protected under the ``Fire'' prompt. Under each render: margin, and for the protected accessories the modified area (held-out recognizer: FaceNet). Green: verified as the subject; red: not verified.}
  \label{fig:accessories}
\end{figure}

\paragraph{Viewpoint sampling.}
Pose-prior sampling improves frontal protection and accounts for most of the cross-viewpoint robustness. The final block in Table~\ref{tab:ablation} compares $K=5$ poses per step (default), $K=1$ and frontal-only optimization. Optimizing only at the frontal pose, at which the single-view metrics are computed, weakens even the frontal protection: the margin rises from $-0.053$ to $+0.022$ and PR falls from $0.65$ to $0.40$. At comparable frontal margins ($+0.022$ vs.\ $+0.007$), prior sampling reduces op-leak and VRL-AUC from $0.85$ and $0.236$ (frontal-only) to $0.57$ and $0.114$ ($K=1$), and further to $0.42$ and $0.083$ ($K=5$).

\begin{table}[t]
  \centering
  \small
  \setlength{\tabcolsep}{3.5pt}
  \caption{Ablations on the 10-subject subset, averaged over the four held-out folds: margin, PR, mod-area and LPIPS. Each block changes one component of the default configuration in the first row (full parameter set and objective, ``Fire'', main glasses, $K=5$). The glasses + face mask row places the separately protected glasses and face mask on one avatar without further optimization.}
  \label{tab:ablation}
  \begin{tabular*}{\textwidth}{@{\extracolsep{\fill}}l l cccc@{}}
    \toprule
    & Variant                  & margin$\downarrow$ & PR$\uparrow$ & mod-area [\%]$\downarrow$ & LPIPS$\downarrow$ \\
    \midrule
    & default                  & $-$0.053           & 0.65         & 8.5                       & 0.097 \\
    \midrule
    \multirow{4}{*}{\rotatebox[origin=c]{90}{\scriptsize \shortstack{Degrees\\of freedom}}}
    & color only               & +0.039             & 0.45         & 6.8                       & 0.086 \\
    & color + position         & +0.035             & 0.43         & 6.9                       & 0.087 \\
    & color + scale + rotation & $-$0.032           & 0.58         & 8.2                       & 0.095 \\
    & all but opacity          & $-$0.035           & 0.60         & 8.1                       & 0.093 \\
    \midrule
    \multirow{4}{*}{\rotatebox[origin=c]{90}{\scriptsize Objective}}
    & w/o style                & $-$0.055           & 0.68         & 8.2                       & 0.091 \\
    & w/o content              & $-$0.097           & 0.78         & 10.8                      & 0.127 \\
    & w/o smoothness           & $-$0.091           & 0.70         & 10.1                      & 0.103 \\
    & w/o growth bound         & $-$0.071           & 0.68         & 9.1                       & 0.098 \\
    \midrule
    \multirow{3}{*}{\rotatebox[origin=c]{90}{\scriptsize Prompt}}
    & Ice                      & $-$0.069           & 0.68         & 8.4                       & 0.089 \\
    & Gold                     & $-$0.064           & 0.65         & 8.3                       & 0.077 \\
    & Galaxy                   & $-$0.067           & 0.68         & 8.6                       & 0.088 \\
    \midrule
    \multirow{6}{*}{\rotatebox[origin=c]{90}{\scriptsize Accessory}}
    & glasses 2                & $-$0.087           & 0.60         & 11.9                      & 0.096 \\
    & glasses 3                & $-$0.022           & 0.48         & 8.3                       & 0.106 \\
    & hat                      & +0.025             & 0.45         & 35.4                      & 0.177 \\
    & face mask                & $-$0.138           & 0.83         & 28.5                      & 0.170 \\
    & carnival mask            & $-$0.237           & 0.88         & 18.8                      & 0.131 \\
    & glasses + face mask      & $-$0.476           & 1.00         & 34.7                      & 0.212 \\
    \midrule
    \multirow{2}{*}{\rotatebox[origin=c]{90}{\scriptsize \shortstack{View-\\point}}}
    & $K=1$                    & +0.007             & 0.50         & 7.6                       & 0.098 \\
    & frontal pose only        & +0.022             & 0.40         & 8.1                       & 0.098 \\
    \bottomrule
  \end{tabular*}
\end{table}

\FloatBarrier
\section{Conclusion}
\label{sec:conclusion}
We presented KENT, which protects rigged 3D Gaussian head avatars from face recognition by optimizing only an attached accessory, without changing the underlying facial representation. On 62 NeRSemble subjects, KENT achieves a~mean protection rate of 0.62 across four held-out recognizers while modifying 8.4\% of visible face pixels. This is comparable to CLIP2Protect, which achieves a~protection rate of 0.61 while modifying 75.4\% of the face. Among the evaluated accessory-based methods, KENT achieves the highest mean protection rate. The viewpoint evaluation further demonstrates reduced identity leakage relative to plain accessories and competing accessory-based methods, although the operating-point leakage remains 0.50. In a~study involving 72 participants, KENT is ranked most natural in 57.3\% of image comparisons and 65.3\% of video comparisons, outperforming the evaluated privacy-preserving alternatives.

\paragraph{Limitations.}
The protection holds against an adversary who observes only rendered frames; a~party holding the raw Gaussian asset can delete the accessory Gaussians and recover the unprotected avatar. Protection also depends on the held-out recognizer and ranges from $0.92$ on MobileFace and FaceNet to $0.13$ on IR152. IR152 is also the recognizer on which Adv-Glasses, NatMask and Protego protect least, and every face-modifying method remains stronger on it.

\section*{LLM Usage Statement}
During the preparation of this manuscript, the authors used Claude for code refinement, grammar correction and language polishing to enhance readability. The final text and code were fully reviewed, approved, and verified by the human authors, who maintain sole responsibility for all claims.

{\small
\bibliographystyle{ieeenat_fullname}
\bibliography{references}
}

\appendix
\section{Protection per held-out recognizer}
\label{sec:supp:perfold}
Table~\ref{tab:supp:retrieval} breaks the retrieval column of Table~\ref{tab:main} down by held-out recognizer, and Table~\ref{tab:supp:vrl} the two viewpoint columns (Sec.~\ref{sec:exp:main}).

\begin{table}[!htbp]
  \centering\small\setlength{\tabcolsep}{3pt}
  \caption{Re@1 and Re@50 per held-out recognizer (lower is better).}
  \label{tab:supp:retrieval}
  \adjustbox{max width=\textwidth}{
  \begin{tabular}{@{}l cccccccc@{}}
    \toprule
    & \multicolumn{2}{c}{FaceNet} & \multicolumn{2}{c}{MobileFace} & \multicolumn{2}{c}{IRSE50} & \multicolumn{2}{c}{IR152} \\
    \cmidrule(lr){2-3} \cmidrule(lr){4-5} \cmidrule(lr){6-7} \cmidrule(lr){8-9}
    Method                 & Re@1 & Re@50 & Re@1 & Re@50 & Re@1 & Re@50 & Re@1 & Re@50 \\
    \midrule
    Unmodified avatar      & 1.00 & 1.00  & 1.00 & 1.00  & 1.00 & 1.00  & 1.00 & 1.00 \\
    Plain accessory        & 0.95 & 1.00  & 1.00 & 1.00  & 1.00 & 1.00  & 1.00 & 1.00 \\
    Random-color accessory & 0.98 & 1.00  & 1.00 & 1.00  & 1.00 & 1.00  & 1.00 & 1.00 \\
    \midrule
    Adv-Glasses            & 0.65 & 0.97  & 0.87 & 1.00  & 1.00 & 1.00  & 1.00 & 1.00 \\
    NatMask                & 0.45 & 0.81  & 0.50 & 0.90  & 0.65 & 1.00  & 0.85 & 1.00 \\
    \ours{}                & 0.02 & 0.37  & 0.10 & 0.32  & 0.48 & 0.85  & 0.85 & 0.98 \\
    \midrule
    Fawkes                 & 0.05 & 0.21  & 0.03 & 0.19  & 0.11 & 0.37  & 0.02 & 0.05 \\
    LowKey                 & 0.18 & 0.52  & 0.06 & 0.37  & 0.24 & 0.55  & 0.08 & 0.19 \\
    CLIP2Protect           & 0.15 & 0.48  & 0.21 & 0.58  & 0.44 & 0.85  & 0.27 & 0.66 \\
    WeakDiffPure           & 0.00 & 0.10  & 0.00 & 0.03  & 0.00 & 0.05  & 0.03 & 0.10 \\
    \midrule
    Protego                & 0.03 & 0.24  & 0.11 & 0.26  & 0.18 & 0.42  & 0.29 & 0.50 \\
    AEGIS                  & 0.00 & 0.06  & 0.00 & 0.00  & 0.00 & 0.00  & 0.03 & 0.19 \\
    \bottomrule
  \end{tabular}}
\end{table}

\begin{table}[!htbp]
  \centering\small\setlength{\tabcolsep}{3pt}
  \caption{VRL-AUC and op-leak per held-out recognizer for the pose-renderable methods and the controls (lower is better).}
  \label{tab:supp:vrl}
  \adjustbox{max width=\textwidth}{
  \begin{tabular}{@{}l cccccccc@{}}
    \toprule
    & \multicolumn{2}{c}{FaceNet} & \multicolumn{2}{c}{MobileFace} & \multicolumn{2}{c}{IRSE50} & \multicolumn{2}{c}{IR152} \\
    \cmidrule(lr){2-3} \cmidrule(lr){4-5} \cmidrule(lr){6-7} \cmidrule(lr){8-9}
    Method                 & AUC        & op-leak   & AUC        & op-leak   & AUC        & op-leak   & AUC        & op-leak \\
    \midrule
    Unmodified avatar      & 0.709      & 1.00      & 0.588      & 1.00      & 0.671      & 1.00      & 0.664      & 1.00 \\
    Plain accessory        & 0.367      & 0.95      & 0.224      & 0.87      & 0.408      & 0.99      & 0.464      & 1.00 \\
    Random-color accessory & 0.462 & 0.98 & 0.275 & 0.93 & 0.409 & 0.99 & 0.494 & 1.00 \\
    \midrule
    NatMask                & 0.138      & 0.61      & 0.067      & 0.47      & 0.152      & 0.74      & 0.259      & 0.93 \\
    \ours{}                & 0.048      & 0.29      & 0.016      & 0.16      & 0.100      & 0.63      & 0.221      & 0.92 \\
    \midrule
    Protego                & 0.301      & 0.83      & 0.193      & 0.79      & 0.307      & 0.92      & 0.326      & 0.94 \\
    AEGIS                  & 0.011      & 0.09      & 0.001      & 0.02      & 0.001      & 0.02      & 0.006      & 0.08 \\
    \bottomrule
  \end{tabular}}
\end{table}

\section{Additional protected renders}
\label{sec:supp:qualitative}
Figure~\ref{fig:qualitative_supp} extends Fig.~\ref{fig:qualitative} to seven further subjects.

\begin{figure}[!htbp]
  \centering
  \includegraphics[width=\textwidth]{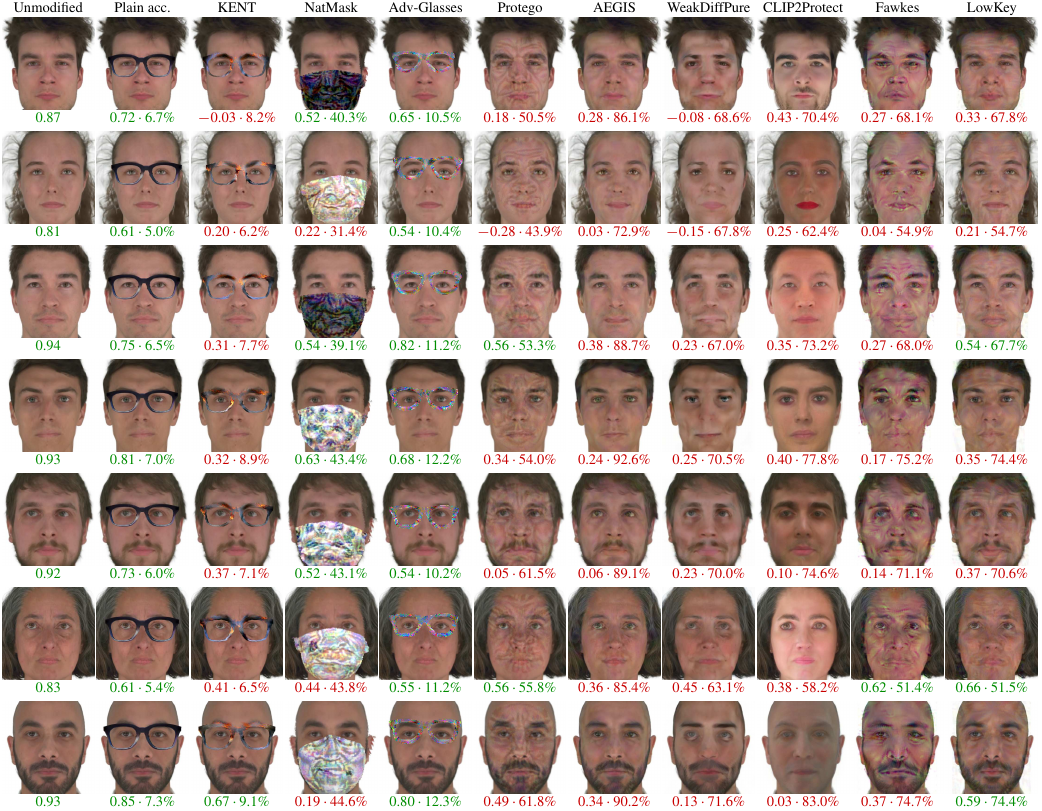}
  \caption{Protected frontal renders for seven further subjects and every compared method (held-out recognizer: FaceNet), in the layout of Fig.~\ref{fig:qualitative}.}
  \label{fig:qualitative_supp}
\end{figure}

\section{Operating point}
\label{sec:supp:far}
The main text reports protection at the threshold of each recognizer at a~false-accept rate of $10^{-3}$ on LFW. Table~\ref{tab:supp:far} adds the operating point at a~false-accept rate of $10^{-2}$, calibrated on the same LFW pairs, whose lower thresholds require a~protected render to lie further from the verification photograph to remain unverified. The thresholds are $0.256$, $0.329$, $0.352$ and $0.498$ at $10^{-3}$ and $0.165$, $0.233$, $0.246$ and $0.400$ at $10^{-2}$ for IR152, IRSE50, MobileFace and FaceNet. At $10^{-2}$, the mean PR over the four folds falls from $0.62$ to $0.39$ for \ours{}, from $0.36$ to $0.10$ for NatMask and from $0.07$ to $0.02$ for Adv-Glasses, whereas the face-modifying methods other than CLIP2Protect keep $0.67$--$0.92$ (from $0.81$--$0.99$). The lower threshold therefore widens the gap between the accessory-based methods, which alter only the region the accessory covers, and the methods that modify the whole face; CLIP2Protect is the exception, falling by a~similar amount as \ours{} (from $0.61$ to $0.38$).

\begin{table}[!htbp]
  \centering\small\setlength{\tabcolsep}{3pt}
  \caption{Protection rate at false-accept rates of $10^{-3}$ and $10^{-2}$ per held-out recognizer.}
  \label{tab:supp:far}
  \adjustbox{max width=\textwidth}{
  \begin{tabular}{@{}l cccccccc@{}}
    \toprule
    & \multicolumn{2}{c}{FaceNet} & \multicolumn{2}{c}{MobileFace} & \multicolumn{2}{c}{IRSE50} & \multicolumn{2}{c}{IR152} \\
    \cmidrule(lr){2-3} \cmidrule(lr){4-5} \cmidrule(lr){6-7} \cmidrule(lr){8-9}
    Method                 & $10^{-3}$ & $10^{-2}$ & $10^{-3}$ & $10^{-2}$ & $10^{-3}$ & $10^{-2}$ & $10^{-3}$ & $10^{-2}$ \\
    \midrule
    Unmodified avatar      & 0.00      & 0.00      & 0.00      & 0.00      & 0.00      & 0.00      & 0.00      & 0.00 \\
    Plain accessory        & 0.02      & 0.00      & 0.02      & 0.02      & 0.00      & 0.00      & 0.00      & 0.00 \\
    Random-color accessory & 0.00      & 0.00      & 0.02      & 0.00      & 0.00      & 0.00      & 0.00      & 0.00 \\
    \midrule
    Adv-Glasses            & 0.16      & 0.05      & 0.11      & 0.02      & 0.02      & 0.00      & 0.00      & 0.00 \\
    NatMask                & 0.40      & 0.19      & 0.66      & 0.18      & 0.23      & 0.03      & 0.13      & 0.00 \\
    \ours{}                & 0.92      & 0.69      & 0.92      & 0.71      & 0.50      & 0.15      & 0.13      & 0.00 \\
    \midrule
    Fawkes                 & 0.90      & 0.85      & 0.97      & 0.85      & 0.89      & 0.66      & 0.98      & 0.95 \\
    LowKey                 & 0.77      & 0.61      & 0.95      & 0.73      & 0.84      & 0.55      & 0.94      & 0.77 \\
    CLIP2Protect           & 0.71      & 0.52      & 0.63      & 0.45      & 0.48      & 0.19      & 0.61      & 0.34 \\
    WeakDiffPure           & 0.97      & 0.89      & 1.00      & 0.97      & 1.00      & 0.94      & 0.97      & 0.85 \\
    \midrule
    Protego                & 0.90      & 0.79      & 0.89      & 0.77      & 0.79      & 0.61      & 0.66      & 0.55 \\
    AEGIS                  & 1.00      & 0.89      & 1.00      & 0.98      & 1.00      & 1.00      & 0.97      & 0.81 \\
    \bottomrule
  \end{tabular}}
\end{table}

\section{Ablations per fold}
\label{sec:supp:ablation}
Table~\ref{tab:supp:ablation} breaks the margin column of Table~\ref{tab:ablation} down by held-out recognizer for every ablation variant; its mean over the four folds is the value of Table~\ref{tab:ablation}, and the w/o style, $\lambda_{\mathrm{sty}}=0.25$, default and $\lambda_{\mathrm{sty}}=1$ rows are the points of Fig.~\ref{fig:stylestrength}.

\section{User-study robustness checks}
\label{sec:supp:usrobust}
\paragraph{(i) Ratings.}
Adding screen order as a covariate did not change the rating results. Screen order was not significant ($p = \pScreenOrder{}$), and the contrast between \ours{} and NatMask remained ($\mathit{OR} = \ORNatMaskScreen{}$, $p_{\text{Holm}} = \pNatMaskScreen{}$). The results were also unchanged when excluding the \NLowReal{} participants whose mean rating of the unmodified avatar was 2 or below, potentially indicating a reversed use of the scale (NatMask $\mathit{OR} = \ORNatMaskNoLowReal{}$, $p_{\text{Holm}} = \pNatMaskNoLowReal{}$).

\paragraph{(ii) Texture cost.}
Shapiro--Wilk tests indicated departures from normality for both texture costs and their difference ($p = \pShapiroOursVanG{}$, $p < .001$, and $p = \pShapiroDoD{}$, respectively). Wilcoxon signed-rank tests nevertheless led to the same conclusions as the paired \textit{t}-tests ($p < .001$, $p = \pWilcoxNatVanM{}$, and $p = \pWilcoxDoD{}$, respectively).

\paragraph{(iii) Rankings.}
Ties occurred on \NTiedScreens{} of \NRankScreens{} ranking screens, all in images. Excluding these screens left the pairwise preference estimates unchanged to two decimal places.

\begin{table}[!h]
  \centering\small\setlength{\tabcolsep}{4pt}
  \caption{Held-out margin per fold and its four-fold mean for the ablation variants on the 10-subject subset (lower is better).}
  \label{tab:supp:ablation}
  \adjustbox{max width=\textwidth}{
  \begin{tabular}{@{}l cccc c@{}}
    \toprule
    Variant                             & FaceNet  & MobileFace & IRSE50   & IR152    & Mean \\
    \midrule
    default (all, $K=5$, Fire, glasses) & $-$0.158 & $-$0.176   & $-$0.013 & +0.135   & $-$0.053 \\
    \midrule
    color only                          & $-$0.047 & $-$0.082   & +0.065   & +0.220   & +0.039 \\
    color + position                    & $-$0.036 & $-$0.103   & +0.063   & +0.216   & +0.035 \\
    color + scale + rotation            & $-$0.107 & $-$0.155   & $-$0.000 & +0.136   & $-$0.032 \\
    all but opacity                     & $-$0.118 & $-$0.157   & +0.005   & +0.133   & $-$0.035 \\
    \midrule
    w/o style                           & $-$0.134 & $-$0.195   & $-$0.030 & +0.138   & $-$0.055 \\
    w/o content                         & $-$0.174 & $-$0.256   & $-$0.060 & +0.103   & $-$0.097 \\
    w/o smoothness                      & $-$0.160 & $-$0.226   & $-$0.039 & +0.062   & $-$0.091 \\
    w/o growth bound                    & $-$0.182 & $-$0.192   & $-$0.023 & +0.111   & $-$0.071 \\
    \midrule
    $\lambda_{\mathrm{sty}}=0.25$       & $-$0.144 & $-$0.193   & $-$0.036 & +0.120   & $-$0.063 \\
    $\lambda_{\mathrm{sty}}=1$          & $-$0.177 & $-$0.186   & +0.007   & +0.117   & $-$0.060 \\
    \midrule
    Ice                                 & $-$0.148 & $-$0.214   & $-$0.030 & +0.118   & $-$0.069 \\
    Gold                                & $-$0.181 & $-$0.173   & $-$0.019 & +0.118   & $-$0.064 \\
    Galaxy                              & $-$0.139 & $-$0.200   & $-$0.040 & +0.112   & $-$0.067 \\
    \midrule
    $K=1$                               & $-$0.074 & $-$0.115   & +0.050   & +0.167   & +0.007 \\
    frontal pose only                   & +0.018   & $-$0.161   & +0.055   & +0.175   & +0.022 \\
    \midrule
    glasses 2                           & $-$0.233 & $-$0.241   & +0.021   & +0.103   & $-$0.087 \\
    glasses 3                           & $-$0.081 & $-$0.177   & +0.051   & +0.121   & $-$0.022 \\
    hat                                 & $-$0.010 & $-$0.147   & +0.010   & +0.245   & +0.025 \\
    face mask                           & $-$0.215 & $-$0.213   & $-$0.144 & +0.019   & $-$0.138 \\
    carnival mask                       & $-$0.251 & $-$0.386   & $-$0.294 & $-$0.016 & $-$0.237 \\
    glasses + face mask                 & $-$0.629 & $-$0.597   & $-$0.456 & $-$0.220 & $-$0.476 \\
    \bottomrule
  \end{tabular}}
\end{table}

\end{document}